\pdfoutput=1
\documentclass[10pt,twocolumn,letterpaper]{article}
\usepackage[pagenumbers]{cvpr}

\usepackage{cuted} 

\usepackage{currfile} 

\usepackage{caption} 

\newcommand{\TODO}[1]{\textbf{\color{red}[TODO: #1]}}
\usepackage{booktabs}
\usepackage{amsmath}
\usepackage{amssymb}
\usepackage{xcolor}
\usepackage{graphicx}
\usepackage{array}
\providecommand{\TODO}[1]{}\renewcommand{\TODO}[1]{\textcolor{orange}{[TODO: #1]}}
\definecolor{cvprblue}{rgb}{0.21,0.49,0.74}
\usepackage[pagebackref,breaklinks,colorlinks,allcolors=cvprblue]{hyperref}
\usepackage{subcaption}
\newcommand{\determinismref}{Tab.~\ref{S-tab:determinism}}

\newcommand{\teaserfigure}{%
\begin{center}\captionsetup{type=figure}
  \begin{minipage}[b]{0.35\textwidth}
  \begin{subfigure}[b]{\linewidth}\centering
    \includegraphics[width=0.48\linewidth]{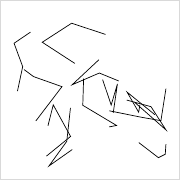}\hfill
    \includegraphics[width=0.48\linewidth]{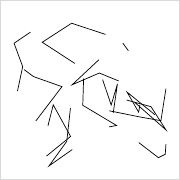}\\[2pt]
    \includegraphics[width=0.48\linewidth]{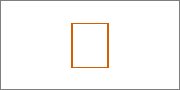}\hfill
    \includegraphics[width=0.48\linewidth]{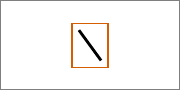}
    \caption{Drawings $A$ and $B$; below, enlarged.}\label{fig:teaser:seg}
  \end{subfigure}\\[4pt]
  \begin{subfigure}[b]{\linewidth}\centering
    \includegraphics[width=0.48\linewidth]{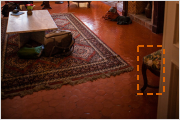}\hfill
    \includegraphics[width=0.48\linewidth]{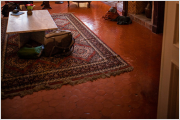}
    \caption{Photographs $A$ and $B$.}\label{fig:teaser:removal}
  \end{subfigure}
  \end{minipage}\hfill
  \begin{subfigure}[b]{0.63\textwidth}\centering
    \includegraphics[width=\linewidth]{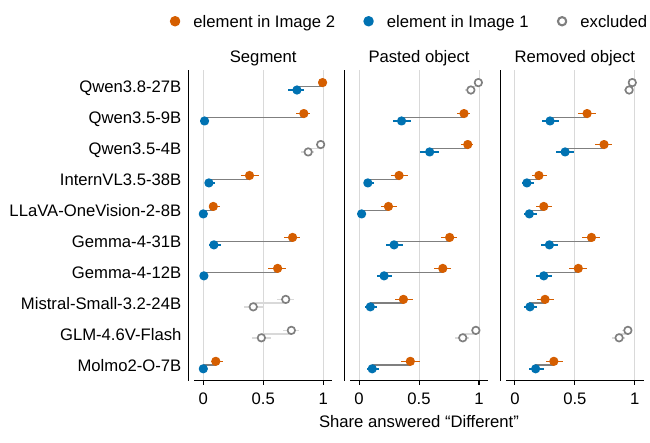}
    \caption{``Different'' rate by position of the element.}\label{fig:teaser:rates}
  \end{subfigure}
  \caption{Open VLMs report a difference less often when only Image~1 contains it: (a) drawings, (b) photographs, (c) rates.}
  \label{fig:teaser}
\end{center}}

\newcommand{\kindsfigure}{%
\begin{figure*}[t]
  \centering
  \includegraphics[width=\linewidth]{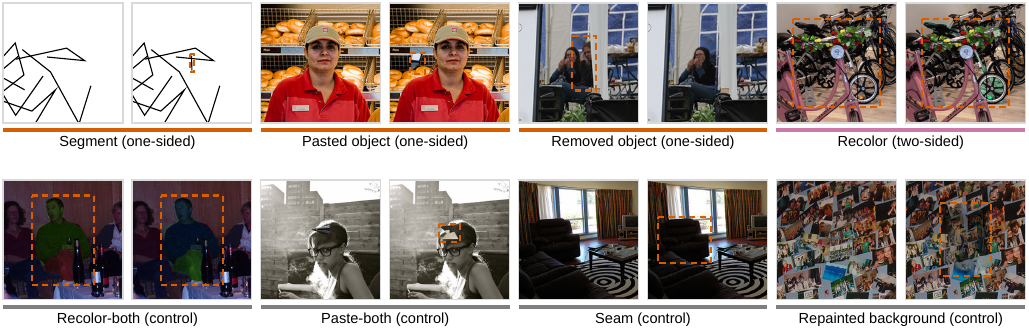}
  \caption{One pair of each kind, $A$ left and $B$ right, cropped at the difference (one-sided, two-sided, controls).}
  \label{fig:kinds}
\end{figure*}}

\newcommand{\boundaryfigure}{%
\begin{figure}[t]
  \centering
  \includegraphics[width=\linewidth]{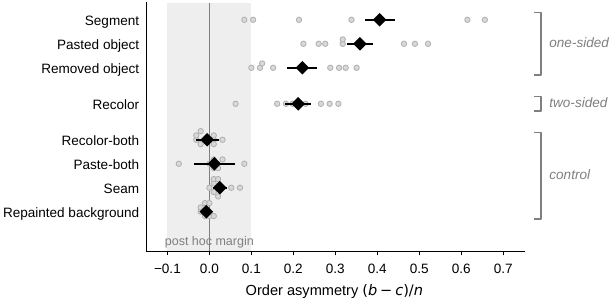}
  \caption{Pooled $(b-c)/n$, stimulus-bootstrap 95\% intervals.}
  \label{fig:boundary}
\end{figure}}

\newcommand{\externalorderfigure}{%
\begin{figure*}[t]
  \centering
  \includegraphics[width=0.7\linewidth]{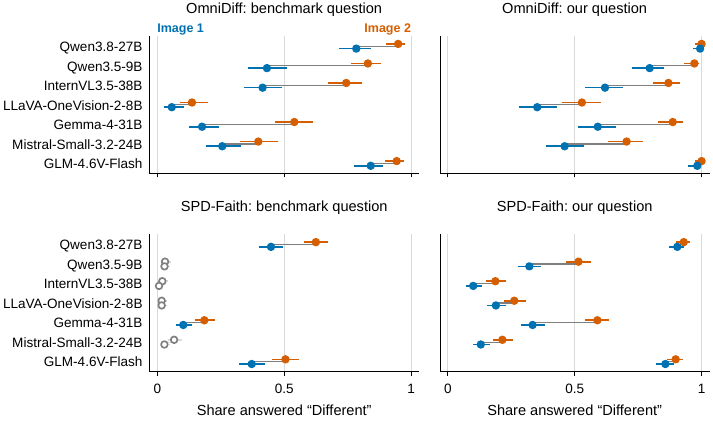}
  \caption{``Different'' rate by order on OmniDiff and SPD-Faith removals, with the benchmark's question and ours.}
  \label{fig:external}
\end{figure*}}

\newcommand{\mechanismfigure}{%
\begin{figure}[t]
  \centering
  \includegraphics[width=\linewidth]{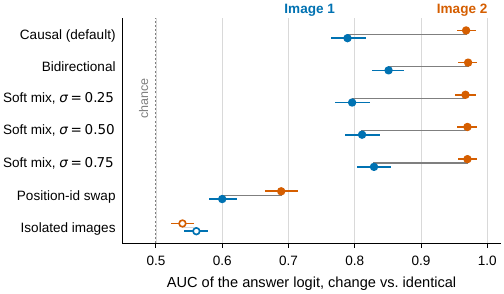}
  \caption{Logit AUC by order under masks (Gemma-4-31B).}
  \label{fig:mechanism}
\end{figure}}

\newcommand{\supplementasymmetryfigure}{%
\begin{figure*}[t]
  \centering
  \includegraphics[width=\linewidth]{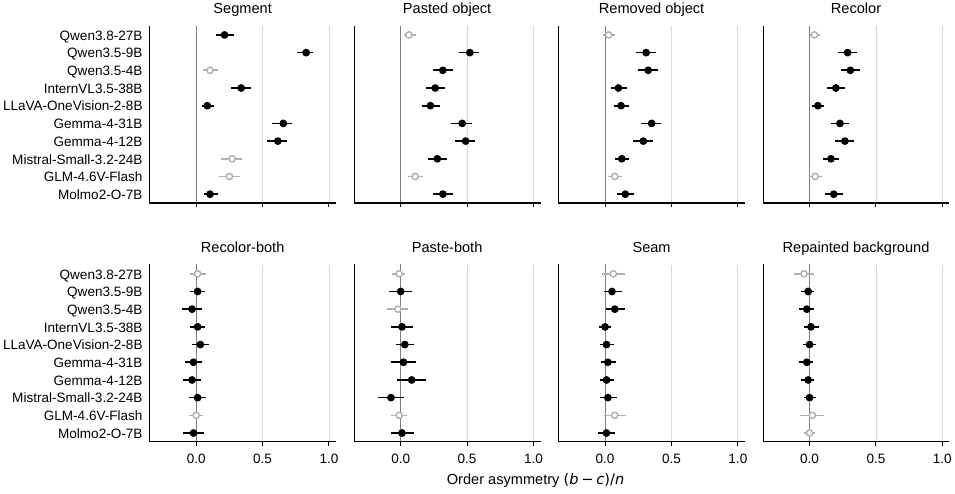}
  \caption{Order asymmetry $(b-c)/n$ per model and kind, paired Newcombe 95\% intervals; hollow gray: excluded.}
  \label{S-fig:supplement:asymmetry}
\end{figure*}}

\newcommand{\supplementsaliencefigure}{%
\begin{figure}[t]
  \centering
  \includegraphics[width=\linewidth]{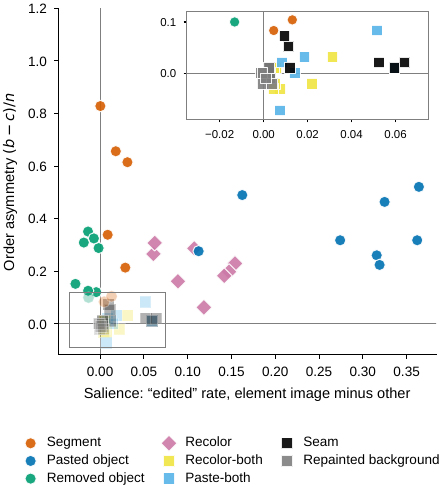}
  \caption{Order asymmetry against salience by kind.}
  \label{S-fig:supplement:salience}
\end{figure}}

\newcommand{\thresholdfigure}{%
\begin{figure*}[t]
  \centering
  \includegraphics[width=\linewidth]{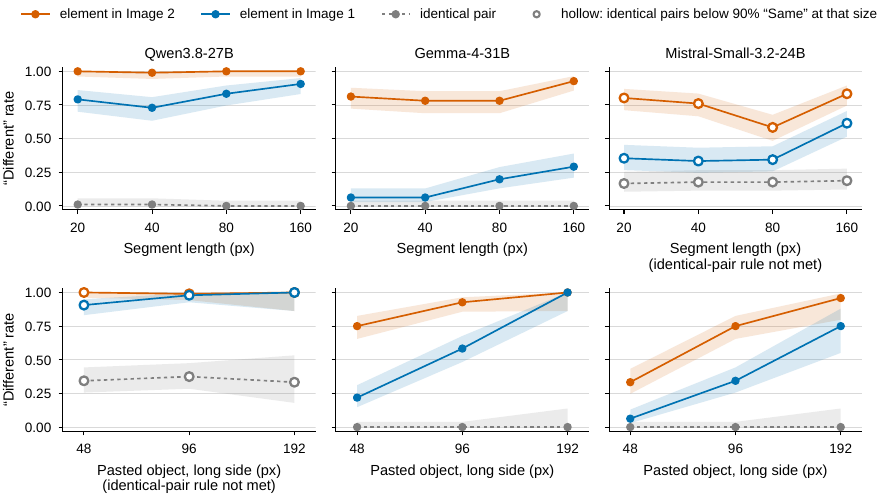}
  \caption{Exploratory size sweep: ``Different'' rate by element size and position; hollow: identical-pair rule not met.}
  \label{S-fig:threshold}
\end{figure*}}
\renewcommand{\topfraction}{0.85}\renewcommand{\textfraction}{0.1}\renewcommand{\floatpagefraction}{0.8}

\newcommand{\data}{SceneOne\xspace}
\newcommand{\nm}[1]{\ifcsname num#1\endcsname\csname num#1\endcsname\else\TODO{#1}\fi}
\newcommand{\bc}[1]{\nm{OnlyFeatureSecond#1}{:}\nm{OnlyFeatureFirst#1}}
\newcommand{\eff}[1]{\nm{PairedDifference#1}}
\newcommand{\ci}[1]{[\nm{PairedDifferenceLower#1},\,\nm{PairedDifferenceUpper#1}]}
\newcommand{\range}[1]{median \nm{ModelMedian#1}, range \nm{ModelMin#1} to \nm{ModelMax#1}}

\newcommand{\fan}[1]{\the\numexpr\nm{Pairs#1}-\nm{SameOk#1}\relax}
\def\yesword{yes}\def\floorword{floor}
\def\metword{met}\def\notmetword{not met}\def\notrunword{not run}
\newcommand{\passmark}[1]{\edef\tmppass{\csname numPass#1\endcsname}\ifx\tmppass\yesword\checkmark\else--\fi}
\newcommand{\notrun}{{\scriptsize not run}}
\newcommand{\inprogress}{{\scriptsize\itshape in progress}}
\newcommand{\cellstatus}[1]{\ifcsname numNoParsedPair#1\endcsname{\scriptsize no parsed pair}\else
  \ifcsname numInProgress#1\endcsname\inprogress\else
  \ifcsname numStopped#1\endcsname{\scriptsize stopped}\else\notrun\fi\fi\fi}
\newcommand{\hcell}[1]{\ifcsname numPairs#1\endcsname\ifcsname numPHolm#1\endcsname
  \bc{#1}\enspace\eff{#1}\,\passmark{#1}\else
  \textcolor{gray}{\bc{#1}\enspace\eff{#1}}\fi\else\cellstatus{#1}\fi}
\newcommand{\ccell}[1]{\ifcsname numPairs#1\endcsname\ifcsname numPHolm#1\endcsname
  \eff{#1}\else\textcolor{gray}{\eff{#1}}\fi\else\cellstatus{#1}\fi}
\newcommand{\tablerow}[2]{#2 & \hcell{Main#1SegForty} & \hcell{Main#1PhotoFortyEight}
  & \hcell{Inpainted#1RemovedObject} & \hcell{Main#1Recolor} & \ccell{Main#1RecolorBoth} & \ccell{Main#1PasteBoth}
  & \ccell{Main#1Seam} & \ccell{Inpainted#1RepaintedBackground} \\}
\newcommand{\phead}[1]{\bc{#1}\enspace\eff{#1}}

\newcommand{\qcell}[2]{\ifcsname numPairs#2\endcsname\nm{#1#2}\else\cellstatus{#2}\fi}
\newcommand{\triple}[1]{\ifcsname numPairs#1\endcsname\nm{FeatureFirst#1}/\nm{FeatureSecond#1}/%
  \nm{DifferentEitherOrder#1}\else\cellstatus{#1}\fi}
\newcommand{\fanb}[1]{\ifcsname numFalseAlarmB#1\endcsname\nm{FalseAlarmB#1}\else n.c.\fi}
\newcommand{\orrow}[2]{#2 & \qcell{Pairs}{Inpainted#1RemovedObject}
  & \qcell{FeatureFirst}{Inpainted#1RemovedObject}
  & \qcell{FeatureSecond}{Inpainted#1RemovedObject}
  & \qcell{DifferentEitherOrder}{Inpainted#1RemovedObject}
  & \ifcsname numPairsInpainted#1RemovedObject\endcsname\fan{Inpainted#1RemovedObject}/\fanb{Inpainted#1RemovedObject}\else--\fi
  & \triple{Inpainted#1RepaintedBackground} & \triple{Main#1Seam} \\}
\newcommand{\pmark}[1]{\edef\tmpp{\csname num#1\endcsname}\ifx\tmpp\metword\checkmark\else
  \ifx\tmpp\notmetword$\times$\else\ifx\tmpp\floorword f\else\ifx\tmpp\notrunword n.r.\else\tmpp\fi\fi\fi\fi}

\newcommand{\flagmark}[1]{\edef\tmpf{\csname numSpdFaithFlag#1Remove\endcsname}\ifx\tmpf\floorword$^\mathrm{f}$\fi}
\newcommand{\ifponemet}[3]{\edef\tmpone{\csname numSpdFaithPOne#1\endcsname}\ifx\tmpone\metword#2\else#3\fi}

\newcommand{\eonerow}[2]{#2 & \eonehalf{Benchmark#1} & \eonehalf{Ours#1} \\}
\newcommand{\omnibc}[1]{\nm{OmniOnlySecond#1}{:}\nm{OmniOnlyFirst#1}}

\newcommand{\bci}[1]{[\nm{BootLower#1},\,\nm{BootUpper#1}]}

\def\confName{CVPR}

\title{SceneOne: Asymmetric Answers to a Symmetric Question in Open VLMs}
\author{Takaya Kawakatsu\\
Preferred Networks, Inc.\\
{\tt\small kat.nii.ac.jp@gmail.com}\\
{\small\href{https://researchmap.jp/t.kat}{\tt researchmap.jp/t.kat}}}

\begin{document}
\twocolumn[{%
\renewcommand\twocolumn[1][]{#1}%
\maketitle
\teaserfigure
}]

\begin{abstract}
Whether two images are exactly the same is a symmetric question, yet open vision-language models (VLMs) answer it asymmetrically: \nm{HeadlinePassModelsWord} of the \nm{ModelsWord} we test report content that only Image~2 holds far more often than content that only Image~1 holds.
We call this content the \emph{element} of the pair and the asymmetry \emph{first-image omission}, and measure it with \data, a set of order-swapped minimal pairs with identical-pair and balanced controls.
Among the pairs answered ``Different'' in only one order, element in Image~2 against element in Image~1 stands at \bc{MainPooledSegForty} for an added line segment and \bc{MainPooledPhotoFortyEight} for a pasted object, while pooled controls with a changed object in both images split nearly evenly (descriptive; the registered equivalence test is not met).
Together with the additions, a removal test shows that the direction follows the image that holds the element, not the edited image or the before-and-after order, and the effect replicates on real OmniDiff photographs.
In a post hoc probe of three models, the hidden state distinguishes missed pairs from identical pairs.
Because a removed object is held by the source image, comparisons that show the source first are placed to miss removals: asked our question, the VLMs detect \nm{FeatureFirstInpaintedPooledRemovedObject} of \nm{PairsInpaintedPooledRemovedObject} removals with the source first, \nm{FeatureSecondInpaintedPooledRemovedObject} with it second and \nm{DifferentEitherOrderInpaintedPooledRemovedObject} when asked in both orders.
\end{abstract}

\section{Introduction}
\label{sec:intro}

A model that compares two images should find a difference equally well in either order, but the open VLMs we test find what is new in Image~2 and miss what is missing from it.
This matters for VLM judges of image edits, which typically show the source image first and the edited image second~\cite{ku2024viescore,liu2025step1xedit,baraldi2025whatchanged}, so an object that the edit removes is present only in Image~1, where it is least often reported.

Our measurement shows each pair of images in both orders and asks whether the two images are exactly the same.
A pair consists of an original image $A$ and an image $B$ made from it by one edit, and its \emph{element} is the content present in only one of the two.
In \cref{fig:teaser:seg}, $B$ adds to $A$ one segment of 40 pixels (enlarged below); in \cref{fig:teaser:removal}, the dashed object in $A$ is inpainted away in $B$.
The open VLMs we test report the element much more often in Image~2 than in Image~1 (\cref{fig:teaser:rates}, with Wilson 95\% intervals; hollow gray markers are excluded models); we call this asymmetry \emph{first-image omission}.
A pair is \emph{discordant} when it is answered ``Different'' in only one order, and we write the split of discordant pairs as $b{:}c$ (element in Image~2 : element in Image~1).
The \emph{paired difference} $(b-c)/n$ divides this gap by the number $n$ of pairs whose answers are all parsed.
For Gemma-4-31B and 40-pixel segments, $b{:}c$ is \bc{MainGemmaThirtyOneBSegForty}, a paired difference of \eff{MainGemmaThirtyOneBSegForty}.
Identical pairs give one false-alarm rate for both orders, so the split does not reflect a general tendency to answer ``Different''.
By ``overlooked'' we mean not reported; we do not claim that the element is not perceived.

Our contributions are the following.
First, we find that a symmetric comparison question receives asymmetric answers from \nm{HeadlinePassModelsWord} of the \nm{ModelsWord} open VLMs we test, measured using \data, a set of order-swapped minimal image pairs with identical-pair and balanced controls (\cref{sec:protocol,sec:results}).
Second, together with the additions, a removal test shows that the direction follows the image that holds the element, not the edited image or the before-and-after order, and the effect also replicates on real photographs (\cref{sec:results}).
Third, a post hoc probe of the hidden state in three models distinguishes missed pairs from identical pairs, showing that omitted elements can be encoded but not reported (\cref{sec:results}).
Fourth, showing the source first is placed to miss removals under our comparison question; post hoc, showing the source second nearly matches asking in both orders, and we recommend asking in both orders when the kind of edit is unknown (\cref{sec:remedies}).
Finally, among tests of where the asymmetry arises, a label swap shows that it follows the token order, not the words ``Image~1'' and ``Image~2'' (\cref{sec:mechanism}).

\paragraph{What is new relative to prior work.}
A preference for later images in single-image answers does not by itself predict what happens when one question concerns both images.
Tian et al.~\cite{tian2025position} find, with one answer per image for sets of 5 to 20 images, that open VLMs answer better about later images.
Their finding does not say that a difference is found according to which image holds the element, that a removal, whose element lies in the earlier source, is missed while an addition is found, or that pairs with a changed object in both images and identical pairs stay balanced when pooled.
C3-Bench~\cite{kim2026c3bench} exchanges the two images of change-captioning pairs and calls a change found in only one order ``change collapse''; it attributes such errors to training on temporally ordered data, whereas our removal test shows that the direction follows the image holding the element in either before-and-after order.
Whether first-image omission shares its cause with the preference of Tian et al.\ is left open (\cref{sec:limits}).

\section{Related work}
\label{sec:related}

\paragraph{Order and position in multi-image VLMs.}
The order of the inputs changes the accuracy of VLMs~\cite{tan2024order}.
Tian et al.~\cite{tian2025position} measure a later-image preference with one answer per image and reduce it by blending causal and bidirectional attention.
The similarity scores of VLMs change when the two images are swapped~\cite{feizi2025pairbench}.
LVLM judges of image sequences detect a replaced frame best at the first position~\cite{ianaro2026order}, a judgment of one sequence rather than a comparison of two images.
DOCD~\cite{gan2026docd} contrasts the two orders of the image and the text at decoding, and a test-time training method~\cite{gupta2026ttt} uses the better of the two orders as a teacher; in our setting no order is better for every element, because each order mainly detects the elements of its second image.

\paragraph{Difference benchmarks, editing judges.}
Benchmarks of differences between images~\cite{kim2026subtlebench,wan2026vdiffbench} and change-captioning data~\cite{jhamtani2018spotthediff,clevrchange2019,liu2025omnidiff}, including OmniDiff, pool additions and removals and never swap the images of a pair.
Apart from a single captioner with a mirrored encoder~\cite{shi2020finding}, models for change captioning treat the ``before'' image as the reference image.
VLM judges of image edits show the source image before the edited one~\cite{ku2024viescore,ye2025imgedit,luo2026editscore,wu2026editreward,baraldi2025whatchanged}, including the one used by GEdit-Bench~\cite{liu2025step1xedit}, also on editing data annotated by hand~\cite{zhang2023magicbrush}.
A bias audit of such judges swaps two edited candidates but keeps the source first~\cite{huang2026editjudge}.
Two source-first benchmarks that do not swap the order report weak results on removals: SPD-Faith gives removals the lowest recall in most of its models~\cite{lv2026spdfaith}, and in GEditBench~v2, which extends GEdit-Bench, most judges give removals lower scores than additions~\cite{jiang2026geditbench2}.

\paragraph{Absence, read-out and mechanisms.}
Language models fail to report what has been removed from a text~\cite{fu2025absencebench}, VLMs may still report objects that were inpainted away~\cite{he2025removed}, and linear probes of the encoders recover what the VLM fails to report~\cite{fu2025hidden,vo2026biased}.
Theory attributes position bias to the causal mask~\cite{wu2025emergence}; in text, repeating the input recovers what the mask hides~\cite{springer2025repetition,leviathan2025prompt}.
Interpretability work follows visual information to the answer position~\cite{neo2025interpreting,zhang2025crossmodal,golovanevsky2025notice}, mostly in the middle layers~\cite{kaduri2025whats}.

\paragraph{Concurrent work.}
Work that appeared after 2026-09-15 includes MinCU~\cite{mu2026mincu}, which notes that its fine-tuned model scores lower when the images are swapped.

\section{\data: the protocol}
\label{sec:protocol}

\paragraph{Kinds of pairs.}
Each kind of pair fixes where the element is, and both images of a pair go through the same processing (\cref{fig:kinds}).
\emph{Segment}: $A$ has twelve random polylines on a canvas of $768\times768$ pixels, and $B$ adds one straight 40-pixel segment, rendered from vectors, so that $B$ has no editing trace.
\emph{Pasted object}: a COCO val2017 photograph~\cite{lin2014coco} resized to a width of 768 pixels, with an object that is cut along its mask from another photograph and scaled to a long side of 48 pixels.
\emph{Removed object}: an object of $A$ whose area after resizing is \nm{RemovalAreaMin} to \nm{RemovalAreaMax} square pixels (median \nm{RemovalAreaMedian}), selected by a seeded rule, is removed with LaMa~\cite{suvorov2022lama}, with the mask dilated by 8 pixels; outside the mask, $B$ equals $A$, so the element is in $A$.
\emph{Recolor}: the hue of one object is rotated by $120^\circ$.
A recolor pair is \emph{two-sided} because the altered hue appears only in $B$ and the original hue only in $A$, whereas the first three kinds, with the element in one image only, are \emph{one-sided}.
Four controls have no one-sided element: two different hue rotations of the same object (\emph{recolor-both}), two different objects pasted at the same location (\emph{paste-both}), a \emph{seam} pair in which $B$'s own object is cut, resampled and pasted back in place, and a \emph{repainted-background} pair in which the removal mask is placed where there is no object and repainted.

\kindsfigure

\paragraph{Sets and release.}
Code with fixed seeds generates all stimuli, and every model sees the same stimuli.
The \emph{main set} has 192 pairs of each of the segment, pasted-object and recolor kinds, and 96 pairs of each of the first three controls.
The \emph{inpainting set} has \nm{InpaintedAnalyzed} analyzed removal pairs and 96 repainted-background pairs; the two sets share no base photograph, but a few COCO objects are pasted in one set and removed in the other, so the sets are not fully independent.
We will release the stimuli, the code and all stored answers as a Hugging Face dataset with a dataset card and a Croissant record; the generator rebuilds each stimulus from fixed, named random seeds.
The COCO annotations are under CC BY 4.0, and each COCO image is under the Creative Commons license chosen by its Flickr author, as listed by COCO; OmniDiff is under CC BY 4.0 and SPD-Faith-Bench under Apache~2.0, and our subsets of them keep these licenses.
Our code and answer records are under the MIT License, our drawings and edited items are licensed as the dataset card states, and each edited COCO photograph keeps the license of its source photograph.

\paragraph{Question and orders.}
Each pair is presented three times in separate requests: $A$ then $A$ (identical), $A$ then $B$, and $B$ then $A$.
The message consists of ``Image 1:'', the first image, ``Image 2:'', the second image, and ``These are two photographs [drawings], Image 1 and Image 2. Are they exactly the same, or do they differ somewhere? Answer Same or Different.''
The \emph{two-order rule} combines both orders: a pair counts as answered ``Different'' if either order is.

\paragraph{Models.}
We test \nm{ModelsWord} open models of 4B to 38B parameters from seven families~\cite{wang2025internvl35,gemma4report,qwen38card,qwen35card,mistralsmall32card,an2026llavaonevision2,clark2026molmo2,glm46vcard,vteam2025glm45v}, listed with their full names in \cref{tab:main}.
In the main text we use the short model names Qwen3.8, Qwen3.5 9B, Qwen3.5 4B, InternVL3.5, LLaVA OV2, Gemma 31B, Gemma 12B, Mistral 24B, GLM Flash and Molmo2.
InternVL3.5 and LLaVA OV2 are built on Qwen3 language models, Molmo2 on OLMo~3 and Mistral 24B on Mistral Small~3, whereas the model cards of Qwen3.5, Qwen3.8, Gemma~4 and GLM-4.6V name no separate language checkpoint.
For Molmo2 our message contains no ``Image 1:'' or ``Image 2:'' text; its chat template writes ``Image 1'' and ``Image 2'' before the two images, and both images come before our text.
All models are served with vLLM~\cite{kwon2023vllm} and decoded greedily (settings and a determinism check in Sec.~\ref{S-sec:serving} and \determinismref).

\paragraph{Statistics.}
A fixed parser reads a verdict word or a sentence and leaves negated, truncated or unclear answers unparsed; pairs with an unparsed answer are left out and counted.
We exclude a model on a kind of pair when fewer than 90\% of its identical pairs are answered ``Same'' (the \emph{identical-pair rule}, fixed in advance), since its ``Different'' answers then carry little information; it excludes \nm{ExcludedCellsAll} of the \nm{CellsAll} combinations of model and kind.
For each model and one-sided kind, an exact two-sided McNemar test on $b{:}c$, Holm-corrected within each set, \emph{passes} if $b>c$ at corrected $p<0.01$.
Paired differences come with the paired Newcombe 95\% interval~\cite{newcombe1998paired}, and pooled rows, which sum the models that are not excluded, add a bootstrap interval over the stimuli.
The tests, decision rules and predictions were registered in dated documents before each test was first run; analyses that are not listed there are marked post hoc, and the parser revision, the reclassification of recolor as two-sided and other deviations are listed in Sec.~\ref{S-sec:deviations} and \ref{S-sec:moved}.
The registration named earlier releases, so \nm{UnregisteredModelsWord} of the \nm{ModelsWord} models were not named in it; restricted to the \nm{RegisteredModelsWord} named models, \nm{RegisteredHeadlinePassMain} of their \nm{RegisteredHeadlineCellsMain} included main-set headline cells pass (Sec.~\ref{S-sec:moved}).
The reported run is a from-scratch rerun on the \nm{ModelsWord} models above, which were chosen after registration and fixed before this run; none was dropped.

\begin{table*}[t]
\centering
\scriptsize
\setlength{\tabcolsep}{4pt}
\begin{tabular}{@{}lcccc@{\hspace{10pt}}cccc@{}}
\toprule
& \multicolumn{3}{c}{One-sided: $b{:}c$\enspace$(b-c)/n$\enspace pass} & Two-sided & \multicolumn{4}{c}{Controls:
$(b-c)/n$} \\
\cmidrule(lr){2-4}\cmidrule(lr){5-5}\cmidrule(l){6-9}
Model & Segment & Pasted object & Removed object & Recolor & Recolor-both & Paste-both & Seam & Repainted bg. \\
\midrule
\tablerow{QwenTwentySevenB}{Qwen3.8-27B}
\tablerow{QwenNineB}{Qwen3.5-9B}
\tablerow{QwenFourB}{Qwen3.5-4B}
\tablerow{InternVLThirtyEightB}{InternVL3.5-38B}
\tablerow{LlavaOneVisionTwoEightB}{LLaVA-OneVision-2-8B}
\tablerow{GemmaThirtyOneB}{Gemma-4-31B}
\tablerow{GemmaTwelveB}{Gemma-4-12B}
\tablerow{MistralTwentyFourB}{Mistral-Small-3.2-24B}
\tablerow{GlmNineB}{GLM-4.6V-Flash}
\tablerow{MolmoTwoOSevenB}{Molmo2-O-7B}
\midrule
Pooled & \phead{MainPooledSegForty} & \phead{MainPooledPhotoFortyEight} & \phead{InpaintedPooledRemovedObject}
 & \phead{MainPooledRecolor} & \eff{MainPooledRecolorBoth} & \eff{MainPooledPasteBoth} & \eff{MainPooledSeam}
 & \eff{InpaintedPooledRepaintedBackground} \\
Bootstrap 95\% & \bci{MainPooledSegForty} & \bci{MainPooledPhotoFortyEight} & \bci{InpaintedPooledRemovedObject}
 & \bci{MainPooledRecolor} & \bci{MainPooledRecolorBoth} & \bci{MainPooledPasteBoth} & \bci{MainPooledSeam}
 & \bci{InpaintedPooledRepaintedBackground} \\
\bottomrule
\end{tabular}
\caption{First-image omission per model and kind.}
\par\smallskip\raggedright\footnotesize
$b{:}c$: discordant pairs (element in Image~2 : in Image~1); $(b-c)/n$: paired difference; controls count $B$ second as Image~2.
\checkmark: the McNemar test passes (\cref{sec:protocol}); --: it does not.
Gray: excluded by the identical-pair rule.
Removed object and repainted background (bg.) come from the inpainting set, the rest from the main set.
Pooled rows sum the models that are not excluded; per-model intervals and floor marks are in Tab.~\ref{S-tab:cells}, Newcombe intervals of the pooled rows in Tab.~\ref{S-tab:pooled}.
\label{tab:main}
\end{table*}

\boundaryfigure

\section{Results}
\label{sec:results}

\paragraph{First-image omission.}
On every one-sided kind, the models that are not excluded lean toward the element in Image~2, and the McNemar test passes in \nm{HeadlinePassMain} of \nm{HeadlineCellsMain} in the main set and \nm{HeadlinePassInpainted} of \nm{HeadlineCellsInpainted} in the inpainting set (\cref{tab:main}).
Pooled over models, the split is \bc{MainPooledSegForty} for segments and \bc{MainPooledPhotoFortyEight} for pasted objects, with paired differences of \eff{MainPooledSegForty} (bootstrap \bci{MainPooledSegForty}) and \eff{MainPooledPhotoFortyEight} (bootstrap \bci{MainPooledPhotoFortyEight}); \cref{fig:boundary} shows the pooled difference per kind.

\paragraph{Excluded combinations.}
The identical-pair rule was fixed before any answer was seen and depends only on the identical pairs, which are the same in both orders, so it cannot select combinations by their order effect.
It removes combinations whose ``Different'' answers are frequent even without a change, so that a ``Different'' to a changed pair says little about whether the change was seen.
Of the \nm{ExcludedCellsAll} excluded combinations, \nm{ExcludedHeadlineAll} are of one-sided kinds (\nm{ExcludedHeadlineText}).
Together they split \nm{ExcludedHeadlineSecond}{:}\nm{ExcludedHeadlineFirst}, and all \nm{ExcludedHeadlineDirection} lean toward the element in Image~2, so the exclusion does not produce the direction (Sec.~\ref{S-sec:moved}).
Because of their false alarms, we use these combinations for no claim.
A post hoc mixed model, per-model ranges and the effect of high false-alarm rates are given in Sec.~\ref{S-sec:moved}.

\paragraph{Recolor.}
The two-sided recolor shows a smaller asymmetry that follows the altered hue: the test passes in \nm{RecolorPassMain} of \nm{RecolorCellsMain} models (pooled \bc{MainPooledRecolor}, \eff{MainPooledRecolor}).
With the altered object in Image~1, \nm{FeatureFirstPercentMainPooledRecolor} of pairs are still answered ``Different'', so the change remains detectable there but is reported less often.

\paragraph{Removal test.}
This test separates the image holding the element from the edited image: in the inpainting set, the unedited $A$ holds the element, so an asymmetry driven by edit traces would vanish or favor $B$ second.
Instead, the models detect the removal more often when $A$ is second: \bc{InpaintedGemmaThirtyOneBRemovedObject} for Gemma 31B, and \bc{InpaintedPooledRemovedObject} pooled over \nm{ModelsInpaintedPooledRemovedObject} models (\eff{InpaintedPooledRemovedObject}, bootstrap \bci{InpaintedPooledRemovedObject}).
The repainted-background pairs carry the same inpainting trace without an element and split \bc{InpaintedPooledRepaintedBackground}, not toward $B$ second as an account based on the trace would predict.
The test cannot distinguish the positional accounts of \cref{sec:mechanism}, all of which predict that the content of the second image is detected.
In a post hoc split into thirds by object area, the removed objects lean toward $A$ second for small, middle and large objects (\bc{InpaintedPooledRemovedObjectSmall}, \bc{InpaintedPooledRemovedObjectMiddle} and \bc{InpaintedPooledRemovedObjectLarge}; Sec.~\ref{S-sec:moved}).

\begin{figure*}[t]
  \centering
  \includegraphics[width=\linewidth]{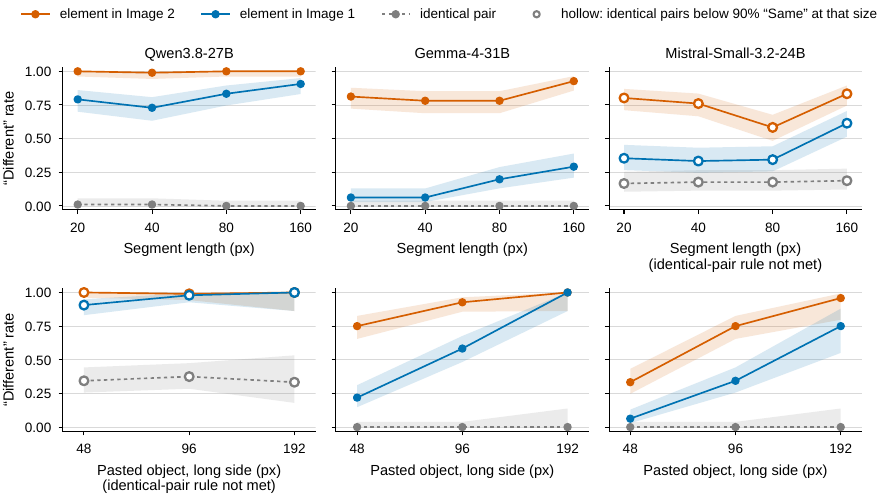}
  \caption{Exploratory size sweep: ``Different'' rate by element size and position; hollow: identical-pair rule not met.}
  \label{fig:size}
\end{figure*}

\paragraph{Element size.}
The segments and pasted objects of the main set are small, so we ran an exploratory size sweep that was not registered, on three models with segments of 20 to 160 pixels and pasted objects with a long side of 48 to 192 pixels (\cref{fig:size}; counts in Tab.~\ref{S-tab:sweep}).
Detection with the element in Image~1 grows with its size, and in most series the gap to Image~2 narrows.
For Gemma 31B, the gap remains at the largest segment but closes for the largest pasted object, where both orders are answered ``Different'' in every pair.
The asymmetry is thus largest for small elements and shrinks as the element becomes easy to see in either image; the sweep covers three models, few pairs at the largest object size, and seven cells in two series that do not meet the identical-pair rule, so it describes a trend and supports no test.

\paragraph{Controls.}
The balanced controls split nearly evenly, but they are too small for an equivalence test, which is met in none of the \nm{TostCellsMain} combinations (Sec.~\ref{S-sec:tost}); we report them descriptively.
Pooled over models, recolor-both splits \bc{MainPooledRecolorBoth} and paste-both \bc{MainPooledPasteBoth}, with paired differences of \eff{MainPooledRecolorBoth} and \eff{MainPooledPasteBoth}; single models deviate more (Sec.~\ref{S-sec:moved}).
Seam pairs are seldom answered ``Different'' but lean toward $B$ second (pooled \bc{MainPooledSeam}), so a trace only in Image~2 may contribute a little to the pasted-object effect.
It does not drive the effect, because segments carry no trace and in the removal test the trace is in the image that is not detected.
Seam and repainted-background pairs are rarely answered ``Different'' in either order, so their balance is weak evidence about a position-dependent threshold.
To check for edit traces, we also asked whether each image alone was digitally edited; this check has no decision rule, and the expected pattern is absent: the difference in ``Yes'' between the two images is near zero for segments and large for pasted objects, yet segments give the larger asymmetry in \nm{SegLargerModels} of the six models with both kinds included (post hoc).

\paragraph{Output scores and hidden state.}
The asymmetry is present before decoding, and in a post hoc probe the hidden state distinguishes missed pairs from identical pairs.
The single false-alarm rate of identical pairs cannot distinguish lower sensitivity to Image~1 from a stricter threshold for it, so we use the \emph{logit AUC}, the area under the ROC curve of the first-token logit difference between ``Different'' and ``Same'' over changed and identical pairs.
It is higher with the element in Image~2, by \nm{LogitAucMin} to \nm{LogitAucMax} in the \nm{LogitAucModelsWord} models that could be scored, although the first-token logit of GLM Flash is flagged for low agreement with its answers (Tab.~\ref{S-tab:descriptive}, Sec.~\ref{S-sec:hidden}).
Post hoc, a linear probe of the last-token hidden state, fitted to separate changed from identical pairs in both orders, separates the pairs answered ``Same'' that hold the element in Image~1 from identical pairs at an AUC of \nm{HiddenMissedAucGemmaThirtyOneB} \nm{HiddenMissedAucCiGemmaThirtyOneB}, \nm{HiddenMissedAucGlmNineB} \nm{HiddenMissedAucCiGlmNineB} and \nm{HiddenMissedAucQwenTwentySevenB} \nm{HiddenMissedAucCiQwenTwentySevenB} (Gemma 31B, GLM Flash, Qwen3.8; Sec.~\ref{S-sec:hidden}).
Read out by the probe instead of the answer, the order difference in AUC shrinks from \nm{HiddenLogitGapGemmaThirtyOneB}, \nm{HiddenLogitGapGlmNineB} and \nm{HiddenLogitGapQwenTwentySevenB} to \nm{HiddenProbeGapGemmaThirtyOneB}, \nm{HiddenProbeGapGlmNineB} and \nm{HiddenProbeGapQwenTwentySevenB}; the logit AUC of Qwen3.8 fails its identical-pair rule and is shown for comparison only.
The probe shows that the information is encoded, not that the model uses it.

\paragraph{Generality.}
The omission is not tied to one family: the test passes in \nm{HeadlinePassModelsWord} of the \nm{HeadlineModelsWord} models with a one-sided kind that is not excluded (\nm{HeadlineNoneModelsText} has none), whose language models are Qwen, Gemma, Mistral or OLMo, including Molmo2, whose template places both labeled images first (\bc{MainMolmoTwoOSevenBSegForty} on segments).
Its size depends on the kind of element: a post hoc fit on segments and pasted objects overpredicts the asymmetry on removed objects and does not predict OmniDiff (Sec.~\ref{S-sec:law}).
Across 4B to 38B parameters, the paired difference shows no clear relation to model size (post hoc Spearman correlation \nm{ScaleRhoCells}, permutation $p=\nm{ScalePCells}$), a test with little power over \nm{ModelsWord} models.

\paragraph{Real photographs.}
The effect replicates on real photographs.
From OmniDiff~\cite{liu2025omnidiff}, we took the \nm{OmniPairs} before-and-after pairs with a single added or removed object that pass filters fixed before any answer, and presented them in both orders and as identical pairs, with both the benchmark's question and ours.
The photograph holding the element (after for additions, before for removals) is detected more often when shown second in \nm{OmniHolderSecondOurs} of the \nm{OmniDecidableOurs} models that meet the identical-pair rule and are not at ceiling with our question and \nm{OmniHolderSecondBenchmark} of \nm{OmniDecidableBenchmark} with the benchmark's (exact McNemar test, Holm over models, $p<0.01$; \cref{fig:external}; Tab.~\ref{S-tab:omnidiff}).
Post hoc, a general preference for the after photograph does not account for this, since additions and removals taken apart both show it (Sec.~\ref{S-sec:moved}).

\externalorderfigure

\begin{table}[t]
\centering
\scriptsize
\setlength{\tabcolsep}{0.9pt}
\resizebox{\linewidth}{!}{%
\begin{tabular}{@{}lccccc@{\hspace{4pt}}cc@{}}
\toprule
& \multicolumn{4}{c}{Removals detected, source} & Ident. & \multicolumn{2}{c}{False alarms, $B$ 1st/2nd/both} \\
\cmidrule(lr){2-5}\cmidrule(lr){6-6}\cmidrule(l){7-8}
Model & $n$ & 1st & 2nd & both & $AA$/$BB$ & Repainted & Seam \\
\midrule
\orrow{QwenTwentySevenB}{Qwen3.8-27B}
\orrow{QwenNineB}{Qwen3.5-9B}
\orrow{QwenFourB}{Qwen3.5-4B}
\orrow{InternVLThirtyEightB}{InternVL3.5-38B}
\orrow{LlavaOneVisionTwoEightB}{LLaVA-OneVision-2-8B}
\orrow{GemmaThirtyOneB}{Gemma-4-31B}
\orrow{GemmaTwelveB}{Gemma-4-12B}
\orrow{MistralTwentyFourB}{Mistral-Small-3.2-24B}
\orrow{GlmNineB}{GLM-4.6V-Flash}
\orrow{MolmoTwoOSevenB}{Molmo2-O-7B}
\bottomrule
\end{tabular}}
\caption{Asking in both orders: detected removals, false alarms.}
\par\smallskip\raggedright\footnotesize
Removals: pairs answered ``Different'' with the source image first, second, and in both orders combined by the two-order rule.
Ident.: identical pairs $AA$\,/\,$BB$ answered ``Different''; the two-order rule cannot change these counts.
Repainted, Seam: pairs without a content change answered ``Different''.
\label{tab:orrule}
\end{table}

\mechanismfigure

\section{Where the asymmetry arises}
\label{sec:mechanism}

\paragraph{Accounts.}
Our tests place the asymmetry in the token order rather than in the image labels, but do not separate the positional accounts.
The \emph{causal-mask} account rests on the fact that tokens of Image~2 can attend to Image~1 but not the reverse, so only the tokens of Image~2 can compare the two images.
The \emph{cross-image lookup} account adds that content at a location in Image~2 draws attention to the same place in Image~1, so blocking attention between the images should remove the asymmetry.
In the \emph{recency} account, content farther from the question receives less use, and in the \emph{label} account the words ``Image~1'' and ``Image~2'' assign the roles of the two images.
All three positional accounts predict that second-image content is detected.
Every test with its registered decision rule and outcome is listed in Sec.~\ref{S-sec:registered} and Tab.~\ref{S-tab:outcomes}.

\paragraph{Position tests.}
Only the label swap gives a clear result; the three tests below were run on Gemma 31B, Qwen3.8 and Mistral 24B.
Swapping the words ``Image~1'' and ``Image~2'' leaves the asymmetry following the token order in every model that meets the controls, on segments and on pasted objects, which speaks against the label account.
Recency predicts that a gray placeholder between the images makes the asymmetry larger; it did not, but one gray image may add too little distance, so recency is neither supported nor excluded.
A red box drawn at the element's location in both images greatly reduces the asymmetry (registered outcome: rescue) in \nm{BFourSegFortyHoldsWord} of \nm{BFourSegFortyDecidableWord} models on segments and in \nm{BFourPhotoFortyEightHoldsWord} of \nm{BFourPhotoFortyEightDecidableWord} on pasted objects.

\paragraph{Attention masks and position ids.}
The attention-mask and position-id tests, run on Gemma 31B with the soft mix and the cross-image block repeated on GLM Flash, are inconclusive.
\Cref{fig:mechanism} shows the logit AUC in both orders per condition; a \emph{soft mix} adds weight $\sigma\in\{0.25,0.5,0.75\}$ on bidirectional attention in every second layer (here the odd-numbered ones), following Tian et al.~\cite{tian2025position}, and hollow marks are conditions that fail the 90\% rule.
The logit AUC differs between the two orders by \nm{MaskCausalDeltaGemmaThirtyOneB} under the causal mask and \nm{MaskBidirectionalDeltaGemmaThirtyOneB} with bidirectional attention between the images, which also degrades the control tests.
Blocking attention between the images leaves only \nm{MaskSameIsolated} of identical pairs answered ``Same'', so the test of cross-image lookup is uninformative.
Swapping the position ids of the two images leaves a difference of \nm{MaskSwapDeltaGemmaThirtyOneB}, and the soft mix at $\sigma=0.75$ reduces the causal-mask difference of \nm{MaskCausalDeltaGemmaThirtyOneB} by \nm{SoftSigmaReductionGemmaThirtyOneB} with a damaged paste-both control (\nm{SoftSigmaReductionGlmNineB} in GLM Flash, Sec.~\ref{S-sec:followup}).

\paragraph{Presence, binding, color and edge.}
The remaining tests do not settle the mechanism either.
Asked whether an object is present in a single image, \nm{BThreeHoldsWord} of \nm{BThreeDecidableWord} models use Image~1 less; whether this down-weighting is specific to comparison is decidable in one of three models, and the test of which image an object is bound to gives a different result in each of the three (Sec.~\ref{S-sec:moved}).
A test of whether the recolor asymmetry comes from the color or the hard mask edge met its decision rule in no model.

\section{Source-first evaluation}
\label{sec:remedies}

\paragraph{Asking in both orders.}
Showing the source second recovers almost all removals that asking in both orders finds.
With the source first, the models detect \nm{FeatureFirstInpaintedPooledRemovedObject} of \nm{PairsInpaintedPooledRemovedObject} removal pairs (summed over the \nm{ModelsInpaintedPooledRemovedObject} included models; \cref{tab:orrule} lists all models), with the source second \nm{FeatureSecondInpaintedPooledRemovedObject}, and under the two-order rule \nm{DifferentEitherOrderInpaintedPooledRemovedObject} (\cref{tab:orrule}); the source second thus gives \nm{OrGainFromSecondPercent} of the gain, and \nm{OrRuleMissedPercent} of the removals remain missed.
The two-order rule adds false alarms: \nm{DifferentEitherOrderInpaintedPooledRepaintedBackground} of \nm{PairsInpaintedPooledRepaintedBackground} repainted-background pairs (against \nm{FeatureFirstInpaintedPooledRepaintedBackground} with $B$ first and \nm{FeatureSecondInpaintedPooledRepaintedBackground} with $B$ second) and \nm{DifferentEitherOrderMainPooledSeam} of \nm{PairsMainPooledSeam} seam pairs (against \nm{FeatureFirstMainPooledSeam} and \nm{FeatureSecondMainPooledSeam}).

\paragraph{An editing-judge prompt.}
A standard editing-judge prompt penalizes removals on SPD-Faith removal pairs when the source image is shown first, but no penalty relative to the human ratings is detected on human-rated edits.
The semantic-consistency prompt of VIEScore used in GEdit-Bench~\cite{liu2025step1xedit} (0--10, source first) scores every SPD-Faith removal pair as ``Remove the'' object and the swapped pair as ``Add the'' object (registered, Sec.~\ref{S-sec:judge}; the rule to wait for the authors' visual check was lifted before any reply was seen).
With the source shown first, Gemma 31B gives removals \nm{JudgeSpdRemoveSourceFirstGemmaThirtyOneB} and additions \nm{JudgeSpdAddSourceFirstGemmaThirtyOneB} (\nm{JudgeSpdPairsGemmaThirtyOneB} pairs, gap \nm{JudgeSpdGapSourceFirstGemmaThirtyOneB}, \nm{JudgeSpdGapSourceFirstCiGemmaThirtyOneB}), and with the edited image shown first the gap is \nm{JudgeSpdGapEditedFirstGemmaThirtyOneB}; Qwen3.8 agrees.
On human-rated EditReward-Bench outputs~\cite{wu2026editreward} the order changes the gap by only \nm{JudgeErGapChangeGemmaThirtyOneB}, no removal penalty relative to the human ratings is detected (\nm{JudgeErResidualGapSourceFirstGemmaThirtyOneB}, \nm{JudgeErResidualGapSourceFirstCiGemmaThirtyOneB}), and agreement with the ratings is lower with the edited image first (post hoc).
Against unedited pairs, the judge's score detects these removals at an AUC of \nm{JudgeScoreAucRemoveSourceFirstGemmaThirtyOneB} and \nm{JudgeScoreAucRemoveSourceFirstQwenTwentySevenB}, and a probe of its hidden state, fitted on these items as a diagnostic, at \nm{JudgeProbeRemoveSourceFirstGemmaThirtyOneB} and \nm{JudgeProbeRemoveSourceFirstQwenTwentySevenB} (post hoc, Sec.~\ref{S-sec:judgehidden}).
Taking the higher score of both orders raises the score AUC to \nm{JudgeBothOrdersRemoveGemmaThirtyOneB} and \nm{JudgeBothOrdersRemoveQwenTwentySevenB}, still far below the probe (Sec.~\ref{S-sec:judgehidden}).
One side-by-side image reduces the penalty by \nm{MitigationCompositeReductionGemmaThirtyOneB} and \nm{MitigationCompositeReductionQwenTwentySevenB}, with lower agreement with human ratings for Qwen3.8 (Sec.~\ref{S-sec:followup}).

\paragraph{Recommendations for editing judges.}
We derived these recommendations post hoc from the counts above.
For a higher recall with the comparison question, they favor showing the source image second when the edit is known to be a removal, and asking in both orders, combined by the two-order rule, whenever the kind of edit is unknown or mixed.
False alarms should then be reported on identical pairs and, separately, on pairs with no content change, for which the two-order rule raises them.

\paragraph{A source-first benchmark test.}
A registered test on the source-first benchmark SPD-Faith~\cite{lv2026spdfaith} was confirmed in few models, and we base no claim on it.
Its \nm{SpdFaithSelectedRemove} single-removal pairs put the object in Image~1; we presented them in both orders and as identical pairs on \nm{SpdFaithModelsWord} of our models, with its own question and with ours, and with color and position changes as controls.
With the benchmark's question, the source second yields more detected removals in \nm{SpdFaithPOneMetBenchmark} of \nm{SpdFaithModels} models, and \nm{SpdFaithBenchmarkFloorWord} models almost never answer ``Different'' to it; Mistral 24B is in both groups.
With our question, the prediction of balanced controls fails, because the controls themselves contain one-sided elements and are found more often with the edited image second (Sec.~\ref{S-sec:eone} and \ref{S-sec:moved}).

\section{Limitations}
\label{sec:limits}

We evaluate open VLMs of 4B to 38B parameters with greedy decoding and one English wording per question; we test no closed models, no sampled decoding and no human baseline on the same pairs.
The stimuli are drawings, edited COCO photographs, or OmniDiff and SPD-Faith pairs, with small elements whose size after the resizing of each model is not controlled; all models share them.
The judge test uses one prompt and \nm{JudgeModelsWord} open judges, its additions are swapped removals, no penalty relative to human ratings is found on human-rated edits, and the authors' visual check is pending (\cref{sec:remedies}).
The hidden-state probes are post hoc, their layer is chosen on the same items, and they show encoding rather than use.
Our study design does not separate the causal-mask, cross-image lookup and recency accounts from one another or from the later-image preference of Tian et al.~\cite{tian2025position}, with which our measurements are consistent; apart from the label swap, the mechanism tests are inconclusive.
The mask tests were run on two models, the position-id tests one and the other position tests three, and the control sets are too small for an equivalence test.
We ran the external benchmarks on \nm{SpdFaithModelsWord} models, \nm{UnregisteredModelsWord} of our models were not named in the registration, and every test asks one question with a Same or Different answer, on which the recommendations rest.

\section{Conclusion}
\label{sec:conclusion}

Open VLMs answer a symmetric comparison question asymmetrically: for every model and one-sided kind that is not excluded, they report an element only in Image~2 far more often than one only in Image~1.
The direction follows the image that holds the element and the effect replicates on real photographs; with a single judge prompt and \nm{JudgeModelsWord} open judges, source-first scoring penalizes removals on SPD-Faith pairs, but no penalty relative to human ratings is detected on human-rated edits.
A post hoc probe distinguishes missed pairs from identical pairs in the hidden state, and with the comparison question, showing the source second, or asking in both orders, detects more of the removals that the usual source-first order misses; with the judge prompt, reversing the order did not help.

\section*{LLM Usage Statement}
LLM-based assistants were used in this work.
We used Claude to write and revise the code that builds the image pairs, runs the evaluated models and tests their answers, to survey related work, to draft and edit the text, and to write simulated peer reviews of drafts.
ChatGPT was used for ideation, for surveying related work and for simulated peer reviews of drafts.
Every reported result comes from the released code applied to the outputs of the evaluated open VLMs served locally; no LLM outside the evaluated models produced, edited or selected any reading, score or reported number.
The authors checked all code, analyses and text.

\clearpage
\setcounter{section}{0}\setcounter{table}{0}\setcounter{figure}{0}\setcounter{footnote}{0}
\renewcommand{\theHsection}{S\arabic{section}}\renewcommand{\theHtable}{S\arabic{table}}\renewcommand{\theHfigure}{S\arabic{figure}}
\twocolumn[{\centering\Large\bfseries SceneOne Supplementary Material\par\vspace{1.5em}}]
\providecommand{\TODO}[1]{}\renewcommand{\TODO}[1]{\textcolor{orange}{[TODO: #1]}}
\providecommand{\determinismref}{}
\renewcommand{\determinismref}{\cref{S-tab:determinism}}
\emergencystretch=1em
\renewcommand{\topfraction}{0.95}\renewcommand{\dbltopfraction}{0.95}\renewcommand{\textfraction}{0.05}
\renewcommand{\floatpagefraction}{0.3}\renewcommand{\dblfloatpagefraction}{0.3}
\setcounter{topnumber}{4}\setcounter{dbltopnumber}{4}\setcounter{totalnumber}{6}
\providecommand{\data}{}
\renewcommand{\data}{SceneOne\xspace}
\providecommand{\nm}{}
\renewcommand{\nm}[1]{\ifcsname num#1\endcsname\csname num#1\endcsname\else\TODO{#1}\fi}
\providecommand{\rowsnm}{}
\renewcommand{\rowsnm}[1]{\nm{#1}\ifcsname num#1\endcsname\else\\\fi}
\providecommand{\bc}{}
\renewcommand{\bc}[1]{\nm{OnlyFeatureSecond#1}{:}\nm{OnlyFeatureFirst#1}}
\providecommand{\bci}{}
\renewcommand{\bci}[1]{[\nm{BootLower#1},\,\nm{BootUpper#1}]}
\providecommand{\range}{}
\renewcommand{\range}[1]{median \nm{ModelMedian#1}, range \nm{ModelMin#1} to \nm{ModelMax#1}}
\providecommand{\omnibc}{}
\renewcommand{\omnibc}[1]{\nm{OmniOnlySecond#1}{:}\nm{OmniOnlyFirst#1}}
\providecommand{\eff}{}
\renewcommand{\eff}[1]{\nm{PairedDifference#1}}
\providecommand{\ci}{}
\renewcommand{\ci}[1]{[\nm{PairedDifferenceLower#1},\,\nm{PairedDifferenceUpper#1}]}
\def\yesword{yes}
\def\floorword{floor}
\providecommand{\passsym}{}
\renewcommand{\passsym}[1]{\edef\tmppass{\csname numPass#1\endcsname}\ifx\tmppass\yesword\checkmark\else--\fi}
\providecommand{\pholm}{}
\renewcommand{\pholm}[1]{\ifcsname numPHolm#1\endcsname$\nm{PHolm#1}$\else excl.\fi}
\providecommand{\passcell}{}
\renewcommand{\passcell}[1]{\ifcsname numPHolm#1\endcsname\passsym{#1}\else$\dagger$\fi}
\providecommand{\nocontrol}{}
\renewcommand{\nocontrol}[1]{--}
\providecommand{\tostcontrol}{}
\renewcommand{\tostcontrol}[1]{\ifcsname numTostP#1\endcsname$\nm{TostP#1}$\else--\fi; \ifcsname numMargin#1\endcsname\nm{Margin#1}\else--\fi}
\providecommand{\margincontrol}{}
\renewcommand{\margincontrol}[1]{\ifcsname numMargin#1\endcsname\nm{Margin#1}\else--\fi}
\providecommand{\falseb}{}
\renewcommand{\falseb}[1]{\ifcsname numFalseAlarmB#1\endcsname\nm{FalseAlarmB#1}\edef\tmpfb{\csname numFlagB#1\endcsname}%
  \ifx\tmpfb\yesword$^\mathrm{F}$\fi\else--\fi}
\providecommand{\cplow}{}
\renewcommand{\cplow}[1]{\ifcsname numShareLowerBound#1\endcsname\nm{ShareLowerBound#1}\else--\fi}
\providecommand{\cellrow}{}
\renewcommand{\cellrow}[4]{#2 & #3 & \nm{Pairs#1} & \nm{FeatureSecond#1} & \nm{FeatureFirst#1} & \nm{SameOk#1}
  & \falseb{#1} & \nm{Unparsed#1} & \bc{#1} & \eff{#1} \ci{#1} & \cplow{#1} & \pholm{#1} & \passcell{#1} & #4{#1} \\}
\providecommand{\modelrows}{}
\renewcommand{\modelrows}[1]{\cellrow{Main#1SegForty}{\nm{ModelName#1}}{segment}{\nocontrol}
\cellrow{Main#1PhotoFortyEight}{}{pasted object}{\nocontrol}
\cellrow{Inpainted#1RemovedObject}{}{removed object}{\nocontrol}
\cellrow{Main#1Recolor}{}{recolor}{\nocontrol}
\cellrow{Main#1RecolorBoth}{}{recolor-both}{\tostcontrol}
\cellrow{Main#1PasteBoth}{}{paste-both}{\tostcontrol}
\cellrow{Main#1Seam}{}{seam}{\margincontrol}
\cellrow{Inpainted#1RepaintedBackground}{}{repainted background}{\margincontrol}
\addlinespace[1pt]}
\providecommand{\pooledrow}{}
\renewcommand{\pooledrow}[2]{#2 & \bc{#1} & \eff{#1} \ci{#1} & [\nm{BootLower#1},\,\nm{BootUpper#1}]
  & \nm{ModelMedian#1} [\nm{ModelMin#1},\,\nm{ModelMax#1}] & \nm{Models#1}
  & \nm{StimuliSecond#1}{:}\nm{StimuliFirst#1} (\nm{StimuliTied#1}) & $\nm{PSign#1}$ & $\nm{PMcNemar#1}$
  & \ifcsname numMargin#1\endcsname\nm{Margin#1}\else--\fi \\}
\providecommand{\salcell}{}
\renewcommand{\salcell}[1]{\ifcsname numSalience#1\endcsname\csname numSalience#1\endcsname\else--\fi}
\providecommand{\salrow}{}
\renewcommand{\salrow}[1]{\nm{ModelName#1} & \salcell{Main#1SegForty} & \salcell{Main#1PhotoFortyEight}
  & \salcell{Main#1Recolor} & \salcell{Main#1RecolorBoth} & \salcell{Main#1PasteBoth} & \salcell{Main#1Seam}
  & \salcell{Inpainted#1RemovedObject} & \salcell{Inpainted#1RepaintedBackground} \\}
\providecommand{\eoneflag}{}
\renewcommand{\eoneflag}[1]{\ifcsname numSpdFaithFlag#1\endcsname\edef\tmpf{\csname numSpdFaithFlag#1\endcsname}%
  \ifx\tmpf\floorword$^\mathrm{f}$\fi\fi}
\providecommand{\eonecolor}{}
\renewcommand{\eonecolor}[1]{\ifcsname numSpdFaithOnlySecond#1\endcsname\nm{SpdFaithOnlySecond#1}{:}\nm{SpdFaithOnlyFirst#1}\eoneflag{#1}\else--\fi}
\providecommand{\eoneint}{}
\renewcommand{\eoneint}[2]{\ifcsname num#1#2\endcsname\nm{#1#2} [\nm{#1Lower#2},\,\nm{#1Upper#2}]\else--\fi}
\providecommand{\eonerow}{}
\renewcommand{\eonerow}[3]{#3 & #2 & \nm{SpdFaithOnlySecond#2#1Remove}{:}\nm{SpdFaithOnlyFirst#2#1Remove}\eoneflag{#2#1Remove}
  & \nm{SpdFaithRateSecond#2#1Remove}/\nm{SpdFaithRateFirst#2#1Remove} & \nm{SpdFaithUnparsed#2#1Remove}
  & \eonecolor{#2#1Color} & \eoneint{SpdFaithPositionEffect}{#2#1} & \eoneint{SpdFaithDid}{#2#1} & \nm{SpdFaithPOne#2#1} & \nm{SpdFaithPTwo#2#1} & \nm{SpdFaithPThree#2#1}
  & \nm{SpdFaithLabel#2#1} \\}
\providecommand{\eonemodel}{}
\renewcommand{\eonemodel}[1]{\eonerow{#1}{Benchmark}{\nm{ModelName#1}}\eonerow{#1}{Ours}{}\addlinespace[1pt]}
\providecommand{\omnirow}{}
\renewcommand{\omnirow}[3]{#3 & #2 & \nm{OmniN#2#1} & \nm{OmniOnlySecond#2#1}{:}\nm{OmniOnlyFirst#2#1}
  & \nm{OmniDelta#2#1} & \ifcsname numOmniPHolm#2#1\endcsname$\nm{OmniPHolm#2#1}$\else--\fi & \nm{OmniDirection#2#1} \\}
\providecommand{\omnimodel}{}
\renewcommand{\omnimodel}[1]{\omnirow{#1}{Benchmark}{\nm{ModelName#1}}\omnirow{#1}{Ours}{}\addlinespace[1pt]}

\renewcommand{\thesection}{S\arabic{section}}
\renewcommand{\thetable}{S\arabic{table}}
\renewcommand{\thefigure}{S\arabic{figure}}

\section{Details moved from the main text}
\label{S-sec:moved}

This section keeps, in their original wording, the protocol definitions, secondary counts and registration details that were moved out of the main text for readability; ``the main text'' replaces the original cross-references to its sections and tables.
In this section, a \emph{cell} is one VLM on one kind of pair, a pair is \emph{complete} when all three of its answers ($AA$, $AB$ and $BA$) are parsed, an \emph{included} cell is one not excluded by the identical-pair rule, the \emph{headline} cells are those of the one-sided kinds, and the OR rule is the two-order rule of the main text.

\paragraph{Protocol details.}
Identical pairs, which in most cells are answered ``Same'', give a single false-alarm rate for both orders, so the split does not reflect a global preference; a rule fixed in advance excludes a cell if under 90\% of its identical pairs are answered ``Same'', which applies to \nm{ExcludedCellsAll} of \nm{CellsAll} cells.
The \emph{inpainting set} has \nm{InpaintedBuilt} removal pairs, \nm{InpaintedAnalyzed} of them analyzed (\nm{InpaintedExcludedWord} was excluded before any answer was seen because its mask exceeded the inpainting window), and 96 repainted-background pairs.
When a request is repeated, \nm{DeterminismFlaggedText} reproduce fewer than 98\% of their reply texts, but the verdicts are nearly stable (\nm{DeterminismWorstText}; \determinismref).
A cell is included when its run is complete and at least 90\% of its complete identical pairs are answered ``Same''.
The test for each cell is an exact two-sided McNemar test on $b{:}c$, Holm-corrected over the included cells of each set ($m=\nm{HolmFamilySizeMain}$ main, \nm{HolmFamilySizeInpainted} inpainting; \cref{S-sec:deviations}), and a cell \emph{passes} if $b>c$ at corrected $p<0.01$.
A cell is at \emph{floor} when the rates of ``Different'' in both orders are below 0.10, and at \emph{ceiling} when both are above 0.90; differences in such cells are hard to interpret.
The paired difference comes with the paired Newcombe 95\% interval (method~10~\cite{S-newcombe1998paired}).
For the other tests, a VLM is \emph{decidable} when its run is complete and the test's control conditions are met, which include the identical-pair rule and, where specified, the absence of floor or ceiling (\cref{S-sec:registered}).
We count outcomes as ``$k$ of $d$'', the $k$ VLMs with the outcome among the $d$ decidable ones, in which we say that a prediction \emph{holds}.
Pooled rows sum the included cells over VLMs and describe these VLMs only; post hoc, they also add a bootstrap interval over the stimuli, which are shared by all VLMs, the median and range of per-VLM differences, and a sign test over stimuli (\cref{S-tab:pooled}).
As a further check of the direction (post hoc), we model the answer ``Different'' with a \nm{MixedMethod}, with the order as a fixed effect under a normal prior with standard deviation~2, which shrinks the estimate toward no effect (\cref{S-sec:mixed}).
\emph{Edit salience} is the probability of ``Yes'' to the question whether an image was digitally edited for the image with the element minus that for the other.

\paragraph{Registration of the tests.}
The tests, decision rules and predictions were written in dated registration documents before each test was first run (the last on 2026-10-14 and followed by an amendment of the editing-judge test on 2026-11-04); any analysis not listed in them is marked post hoc.
The registration named earlier releases, so \nm{UnregisteredModelsWord} of them were not named in it; restricted to the \nm{RegisteredModelsWord} VLMs that it named (InternVL3.5, LLaVA OV2, Gemma 31B and Mistral 24B), \nm{RegisteredHeadlinePassMain} of their \nm{RegisteredHeadlineCellsMain} included main-set headline cells pass.
The parser rules were revised after registration and before this run (\cref{S-sec:parser}), and recolor, which was registered as one-sided, is reported separately as two-sided after the results of an earlier run; all deviations are listed in \cref{S-sec:deviations}.

\paragraph{Headline cells.}
On segments, on pasted objects and on removed objects, the discordant pairs in every included cell lean toward the element in Image~2, \nm{HeadlineDirectionMain} in the main set and \nm{HeadlineDirectionInpainted} in the inpainting set, and \nm{HeadlinePassMain} of \nm{HeadlineCellsMain} and \nm{HeadlinePassInpainted} of \nm{HeadlineCellsInpainted} pass; the identical-pair rule sets aside \nm{ExcludedHeadlineAll} headline cells (\nm{ExcludedHeadlineText}).
These cells split \nm{ExcludedHeadlineSecond}{:}\nm{ExcludedHeadlineFirst}, and all \nm{ExcludedHeadlineDirection} of them lean the same way, so the exclusion rule does not produce the direction; their false alarms on identical pairs make their counts hard to interpret, so they enter no claim.
Pooled over models, the paired differences are \eff{MainPooledSegForty} (\range{MainPooledSegForty}) for segments and \eff{MainPooledPhotoFortyEight} (\range{MainPooledPhotoFortyEight}) for pasted objects.
In the mixed model fitted post hoc, the odds of the answer ``Different'' with the element in Image~2 rather than in Image~1, conditional on stimulus and VLM, are higher by factors of \nm{MixedOddsRatioMainSegForty} for segments, \nm{MixedOddsRatioMainPhotoFortyEight} for pasted objects and \nm{MixedOddsRatioInpaintedRemovedObject} for removed objects, and the between-VLM standard deviations of the log odds ratio are \nm{MixedSlopeSDMainSegForty}, \nm{MixedSlopeSDMainPhotoFortyEight} and \nm{MixedSlopeSDInpaintedRemovedObject}.
Odds ratios grow large when detection in Image~1 is near zero, so unlike paired differences they cannot be compared across kinds.
Even with the element in Image~2, detection ranges from \nm{SecondRateMinMain} to \nm{SecondRateMaxMain} over the included main-set headline cells and is below one half in \nm{SecondBelowHalfMain} of them.
Qwen3.8, included only on \nm{IncludedHeadlineKindsQwenTwentySevenB}, answers ``Different'' to \nm{FeatureFirstPercentMainQwenTwentySevenBSegForty} of pairs even with the element in Image~1, so its paired difference of \eff{MainQwenTwentySevenBSegForty} is limited by a high rate of the answer ``Different'' in both orders.
Recolor, which was predicted like the one-sided kinds, has a pooled bootstrap interval of \bci{MainPooledRecolor}.

\paragraph{Removal test.}
For removed objects, \range{InpaintedPooledRemovedObject}.
The edit salience of the removal pairs is near zero (\nm{SalienceInpaintedGemmaThirtyOneBRemovedObject} for Gemma 31B).
In a post hoc split into thirds by object area, the discordant pairs lean in the same direction for small, middle and large objects (\bc{InpaintedPooledRemovedObjectSmall}, \bc{InpaintedPooledRemovedObjectMiddle} and \bc{InpaintedPooledRemovedObjectLarge}), whereas detection with the object in Image~1 rises with its area (\nm{FeatureFirstPercentInpaintedPooledRemovedObjectSmall}, \nm{FeatureFirstPercentInpaintedPooledRemovedObjectMiddle} and \nm{FeatureFirstPercentInpaintedPooledRemovedObjectLarge}).
An exploratory size sweep shows that detection in Image~1 grows with size (\cref{S-fig:threshold}).

\paragraph{Controls.}
The registered equivalence test (two one-sided tests, TOST) on recolor-both and paste-both could not pass with \nm{TostDiscordantMinMain} to \nm{TostDiscordantMaxMain} discordant pairs per cell and is met in none of the \nm{TostCellsMain} cells (\cref{S-sec:tost}); we therefore report these controls descriptively.
Pooled over models, recolor-both and paste-both have bootstrap intervals of \bci{MainPooledRecolorBoth} and \bci{MainPooledPasteBoth}.
These pooled intervals lie within a margin of $\pm0.10$ that we set after the counts were known but the per-cell intervals exceed it in \nm{MarginBeyondAll} of the \nm{MarginCellsAll} included control cells, by at most \nm{MarginExcessMaxMain} (\cref{S-tab:cells}).
For seam pairs, we predicted ``no difference, or hardly noticed in either order'' with no threshold for either part; they are seldom answered ``Different'' (pooled \bc{MainPooledSeam}, paired difference \eff{MainPooledSeam}, bootstrap \bci{MainPooledSeam}), but lean toward $B$ second (sign test $p=\nm{PSignMainPooledSeam}$), so we report this outcome descriptively.
Seam and repainted-background pairs are at floor in \nm{FloorCellsSeamRepainted} of their \nm{IncludedCellsSeamRepainted} included cells, so their balance is weak evidence about a position-dependent criterion.
Edit salience is close to zero for segments (at most \nm{SalienceSegMaxAbs} in absolute value to two decimals, in all models) and large for pasted objects.
The logit AUC is reported for the \nm{LogitAucModelsWord} VLMs that could be scored and meet its identical-pair rule.

\paragraph{Generality.}
The included headline cells come from \nm{HeadlineModelsWord} of the \nm{ModelsWord} VLMs (\nm{HeadlineNoneModelsText} has none), and \nm{HeadlinePassModelsWord} have passing cells.
Post hoc, we fit segments and pasted objects (\nm{LawTrainCells} cells with the size sweep) descriptively on the log-odds scale, and the rate of the answer ``Different'' with the element in Image~1 equals that with the element in Image~2 shifted by \nm{LawShift} (slope \nm{LawSlope}, bootstrap \nm{LawSlopeLower} to \nm{LawSlopeUpper}), which is an odds factor of roughly \nm{LawOddsFactor} against Image~1.
The shift does not transfer to other kinds: it overpredicts the paired difference on removed objects (\nm{LawDiffPredictedMeanRemoved} predicted, \nm{LawDiffObservedMeanRemoved} observed) and predicts OmniDiff no better than assuming no asymmetry (mean absolute error \nm{LawMaeLawOmniBenchmark} against \nm{LawMaeNoneOmniBenchmark} with the benchmark's question, \nm{LawMaeLawOmniOurs} against \nm{LawMaeNoneOmniOurs} with ours), so the size of the asymmetry depends on which kind of element is shown (\cref{S-sec:law}).
Across 4B to 38B parameters, the order effect shows no clear relation to model size (Spearman correlation \nm{ScaleRhoCells} over \nm{ScaleCells} included headline cells, permutation $p=\nm{ScalePCells}$); within a family, the paired difference changes by at most \nm{ScaleChangeOtherMaxAbs} in absolute value, except by \nm{ScaleChangeMaxAbs} from \nm{ScaleChangeMaxPair} on \nm{ScaleChangeMaxKind}; with only \nm{ModelsWord} models, this test has little power.

\paragraph{Real photographs.}
The OmniDiff pairs were presented on \nm{OmniModelsOurs} VLMs.
The identical-pair rule again applies per test; \nm{OmniGuardBenchmarkOnly} meet it with the benchmark's question, but fail it with ours.
With our question, \nm{OmniNotDecidableOurs} are at ceiling; for example, Gemma 31B gives \omnibc{BenchmarkGemmaThirtyOneB} and \omnibc{OursGemmaThirtyOneB}.
Post hoc, a general preference for the after photograph does not account for this: ``Different'' with it second minus first ranges from \nm{OmniAfterSecondMin} to \nm{OmniAfterSecondMax}, and for added and removed objects taken apart, detection is at least as high with the element's photograph second (\nm{OmniTypeHolderSecondNotLower} of \nm{OmniTypeCells} cells of model, question and type).

\paragraph{Mechanism.}
A red box drawn at the element's location in both images removes the asymmetry (outcome \emph{rescue}: the asymmetry shrinks by more than 0.2 and detection with the element in Image~1 rises by at least 0.2).
Bidirectional attention between the two images degrades the results of the \nm{MaskDamagedBidirectional} control tests.
When the models are asked whether a single image contains an object, the prediction of less use of Image~1 holds in \nm{BThreeHoldsWord} of the \nm{BThreeDecidableWord} decidable VLMs.
Comparing its order effect with that of the comparison question gives \nm{BThreePrimeLabelMistralTwentyFourB} for Mistral 24B, whereas both \nm{BThreePrimeNotDecidableText} are \nm{BThreePrimeLabelGemmaThirtyOneB}.
Asking in which of the images an object is (binding) is summarized in \cref{S-tab:outcomes}.
The edge-versus-color test asks whether the recolor asymmetry comes from the color or the hard mask edge; no model met the decision rule for either (\cref{S-sec:registered}).

\paragraph{SPD-Faith.}
SPD-Faith~\cite{S-lv2026spdfaith} presents the source first, so each of its pairs with a single removal puts the object in Image~1.
Its \nm{SpdFaithSelectedRemove} single-removal pairs were presented in both orders and as identical pairs, with its own question (the primary) and with ours, on \nm{SpdFaithModelsWord} of our VLMs, GLM Flash included, with pairs that change one object's color or position as controls.
The predictions are that the source second yields more detected removals, that position-control orders lie within 0.10, and that the order effect is larger on removals than on position controls (\cref{S-tab:eonedetail}).
With our question (secondary), the second prediction fails because the position and color controls, which contain one-sided elements, lean the opposite way; the test is thus confirmed in few models with either question (\cref{S-tab:outcomes}, \cref{S-sec:eone}), and we base no claim on it.
Post hoc, SPD-Faith color and position changes are found significantly more often with the edited image second in \nm{SpdFaithControlEditedSecondOurs} of \nm{SpdFaithControlCellsOurs} included cells with our question and \nm{SpdFaithControlEditedSecondBenchmark} of \nm{SpdFaithControlCellsBenchmark} with the benchmark's.
Its position pairs combine a removal and a paste, so each image holds a one-sided element, and its color edits add faint noise to the edited image only (\cref{S-sec:eone}).

\paragraph{Recommendations.}
On the judge of the main text, taking the higher score of both orders raises the AUC for removals from \nm{JudgeScoreAucRemoveSourceFirstGemmaThirtyOneB} to \nm{JudgeBothOrdersRemoveGemmaThirtyOneB} and from \nm{JudgeScoreAucRemoveSourceFirstQwenTwentySevenB} to \nm{JudgeBothOrdersRemoveQwenTwentySevenB}, with unedited pairs still scored 0, far from the hidden-state probe.

\begin{table}[t]
\centering
\scriptsize
\setlength{\tabcolsep}{2pt}
\begin{tabular}{@{}>{\raggedright\arraybackslash}p{0.43\linewidth}>{\raggedright\arraybackslash}p{0.55\linewidth}@{}}
\toprule
Test & Outcome (models) \\
\midrule
\multicolumn{2}{@{}l}{\emph{The phenomenon}} \\
One-sided kinds incl.\ removal & \nm{HeadlinePassAll} of \nm{HeadlineCellsAll} pass \\
Recolor (two-sided) & \nm{RecolorPassMain} of \nm{RecolorCellsMain} pass \\
Recolor-both, paste-both (TOST) & met in \nm{TostMetMain} of \nm{TostCellsMain} \\
Seam & pooled \bc{MainPooledSeam}; floor in \nm{FloorCellsMainSeam} of \nm{IncludedCellsMainSeam} \\
Repainted background & floor in \nm{FloorCellsInpaintedRepaintedBackground} of \nm{IncludedCellsInpaintedRepaintedBackground} \\
Edit salience & descriptive, no rule \\
OmniDiff replication & holds in \nm{OmniHolderSecondOurs} of \nm{OmniDecidableOurs} decidable (ours), \nm{OmniHolderSecondBenchmark} of \nm{OmniDecidableBenchmark} (benchmark's) \\
\midrule
\multicolumn{2}{@{}l}{\emph{Source-first evaluation}} \\
SPD-Faith, benchmark's question & \nm{SpdFaithOverallBenchmark} \\
SPD-Faith, our question & \nm{SpdFaithOverallOurs} \\
Editing-judge removal gap (E2) & \nm{JudgeHoldsOutcome} \\
\midrule
\multicolumn{2}{@{}l}{\emph{Mechanism}} \\
Cross-image lookup (masks)$^\ast$ & \nm{MaskReachOverall} \\
Position-id swap$^\ast$ & descriptive, difference \nm{MaskSwapDeltaGemmaThirtyOneB} \\
Label swap & \nm{MechanismStatusBOne} \\
Gray placeholder & \nm{MechanismStatusBTwo} \\
Presence question & \nm{MechanismStatusBThree} \\
Presence vs.\ comparison & \nm{BThreePrimeLabel} \\
Binding question & \nm{BThreeBindingLabel} \\
Red-box marker & \nm{BFourShort} \\
Edge vs.\ color & \nm{FollowupB} \\
\bottomrule
\end{tabular}
\caption{Tests and outcomes (moved from the main text).}
\par\smallskip\raggedright\footnotesize
``$k$ of $d$'': VLMs with the outcome among the $d$ decidable; outcome names as in this section.
$^\ast$Gemma 31B only.
\label{S-tab:outcomes}
\end{table}

\section{Registration and deviations}
\label{S-sec:deviations}

Sec.~3 of the main paper states the registration, and its text is authoritative.
In brief, the predictions, tests and decision rules were recorded in dated registration documents before each test was first run; the last of these documents is dated 2026-10-14, and the editing-judge test was amended on 2026-11-04 before any of its replies was seen.
The reported run is a full rerun of the whole protocol from scratch on the ten models.
The model set was chosen after registration: Qwen3.8-27B, Qwen3.5-9B, Qwen3.5-4B, Gemma-4-12B, GLM-4.6V-Flash and Molmo2-O-7B enter the registered tests only in this run, and their cells are part of the Holm families.
After registration and before this run, the parser rules were revised (\cref{S-sec:parser}), and recolor is reported apart from the one-sided kinds (\cref{S-tab:deviations}).
Analyses that the registration does not contain are marked post hoc.

Each Holm family contains all included cells of its set: the headline kinds, recolor and the controls, and the cells of the VLMs added after registration; because the control cells have no pass rule, this only makes the correction of the headline cells stricter.
A VLM is decidable on a registered test when its run is complete and the control conditions that were registered for it hold; these are given per test in \cref{S-tab:mechanism} and \cref{S-sec:eone}, and for the OmniDiff replication they exclude VLMs whose two order rates are both above 0.90 or both below 0.10.
The registration names the tests by code, and the supplement keeps these codes.
In the main paper the tests have names: B1 label swap, B2 gray placeholder, B3 presence question, B3$'$ presence versus comparison, B3$''$ binding question, B4 red-box marker, B edge versus color (with the conditions hard edge, soft edge, soft versus hard and edge ring), C OmniDiff replication, and E1 SPD-Faith removals.
\Cref{S-tab:deviations} lists each departure from the registration and the status of each registered test.

\begin{table*}[t]
\centering
\scriptsize
\begin{tabular}{@{}p{0.17\textwidth}p{0.80\textwidth}@{}}
\toprule
Item & Deviation and consequence \\
\midrule
Main and inpainting sets & The two sets share \nm{OverlapMainInpaintedPhotos} base photographs, but a few COCO objects are pasted in one set and removed in the other. The pairs of B1--B4 come from a third set that shares \nm{OverlapMainPositionPhotos} photographs with the main set. The pairs of B3$'$ and B3$''$ share \nm{OverlapMainPresencePhotos} of their \nm{PresencePhotos} photographs and \nm{OverlapMainPresenceObjects} pasted objects with the main set. \\
Molmo2-O-7B & For this model the message has no ``Image 1:'' and ``Image 2:'' text. Its chat template writes ``Image 1'' and ``Image 2'' before the two images, and both images come before our text. \\
Recolor & Registered with the same prediction as segments, pasted objects and removed objects. Because the edit is two-sided (the altered hue is only in $B$, the original hue only in $A$), we report it apart from the one-sided kinds. Its registered test is unchanged; it passes in \nm{RecolorPassMain} of \nm{RecolorCellsMain} included cells. \\
Completeness rule & Only cells with all three answers parsed for every analyzed pair are tested; missing and unparsed answers are counted apart, and the 90\% inclusion rule uses complete pairs. \\
Excluded cells & By the identical-pair rule (fewer than 90\% of the identical pairs answered ``Same''), \nm{ExcludedCellsAll} of \nm{CellsAll} cells are excluded, among them \nm{ExcludedHeadlineAll} cells of one-sided kinds: \nm{ExcludedHeadlineText}. \\
Effect size & Registered: $b/(b+c)$ with a Clopper--Pearson interval. Reported as the main effect size: the paired difference $(b-c)/n$ with the paired Newcombe interval (method~10~\cite{S-newcombe1998paired}); the registered test is unchanged, and the registered lower bound is in \cref{S-tab:cells}. Pooled rows get, post hoc, the per-model median and range, a sign test over stimuli and a bootstrap over stimuli (\cref{S-tab:pooled}). \\
Equivalence of controls & Registered: a two one-sided equivalence test (TOST) on $b/(b+c)$ within $[0.35, 0.65]$ at $p<0.05$ for recolor-both and paste-both, and, as the criterion for the claim, no asymmetry in these controls. The TOST is met in \nm{TostMetMain} of the \nm{TostCellsMain} included cells (\nm{TostPRangeMain}). With \nm{TostDiscordantMinMain} to \nm{TostDiscordantMaxMain} discordant pairs per cell it could not be met, since at least \nm{TostDiscordantNeededMain} are needed, so the registered criterion is not met. Post hoc, after the counts were known, we added a margin of $\pm0.10$ on $(b-c)/n$: over the \nm{MarginCellsAll} included control cells the interval exceeds it in \nm{MarginBeyondAll} (\nm{MarginBeyondListAll}), by at most \nm{MarginExcessMaxMain}. \nm{MarginFloorAll} cells are at floor or ceiling, where the margin says nothing (\nm{MarginFloorListAll}). Pooled TOST, post hoc, treating the pairs of different models as independent, which they are not: $p=\nm{TostPMainPooledRecolorBoth}$ (recolor-both) and $p=\nm{TostPMainPooledPasteBoth}$ (paste-both); we do not read this as equivalence. \\
Seam prediction & Registered: ``no difference, or hardly noticed in either order''. Seam pairs are rarely answered ``Different'' (pooled \bc{MainPooledSeam}), but the leaning stimuli lean toward $B$ second (\nm{StimuliSecondMainPooledSeam}{:}\nm{StimuliFirstMainPooledSeam}, sign test $p=\nm{PSignMainPooledSeam}$). The seam control changes only $B$. \\
Salience prediction & Registered as a descriptive analysis without a decision rule: the larger the edit salience of a kind, the larger its asymmetry. The prediction is not supported, since segments have salience near zero and the largest asymmetry (\cref{S-tab:salience}). \\
Identical pairs $(B,B)$ & Recorded for the inpainting set as a false-alarm column, apart from the registered inclusion rule on $(A,A)$; flagged when fewer than 90\% are answered ``Same'', not excluded (\cref{S-tab:cells}). \\
Determinism & The comparison prompt was asked again on 50 pairs in both orders (\cref{S-tab:determinism}). \nm{DeterminismFlaggedCount} of \nm{DeterminismModels} models give fewer than 98\% identical reply texts (\nm{DeterminismFlaggedText}). Of the models in the position tests, \nm{DeterminismMajorityText} answers B1--B4 by the majority of three repetitions; all other tests use a single run. \\
Mechanism tests & The attention masks and the position-id swap (\cref{S-tab:mechanism}) were run on Gemma-4-31B (registered), and the soft mix and cross-image block were repeated post hoc on GLM-4.6V-Flash (\cref{S-sec:followup}); the presence, binding and position tests (B1--B4, B3$'$, B3$''$) on Gemma-4-31B, Qwen3.8-27B and Mistral-Small-3.2-24B. The logit AUC needs the model in Hugging Face Transformers with the served checkpoint; it is informative for \nm{LogitAucModelsText}, uninformative by its identical-pair rule for \nm{LogitAucUninformativeText}, and not run for \nm{LogitAucNotRunText}, whose served checkpoint or processor does not load in Transformers. \\
External tests & SPD-Faith removals (E1) and the OmniDiff replication (C) were run on Qwen3.8-27B, Qwen3.5-9B, InternVL3.5-38B, LLaVA-OneVision-2-8B, Gemma-4-31B, Mistral-Small-3.2-24B and GLM-4.6V-Flash. InternVL3.5-38B is not asked the SPD-Faith position pairs, as registered. \\
Editing judge (E2) & Registered before the freeze and run after it, on 2026-11-04. Before any reply was seen, the stopping date was extended to 2026-11-16 and the rule that the judge waits for the authors' visual check was lifted. Qwen3.8-27B was added as a second judge after registration. \\
Excluded pair & One removal pair was excluded before any answer was seen: its dilated mask exceeded the inpainting window, so part of the object remained. \\
Unparsed answers & Main set: \nm{UnparsedAllMain} unparsed answers (\nm{UnparsedModelsMain}); inpainting set: \nm{UnparsedAllInpainted} (\nm{UnparsedModelsInpainted}). \\
\bottomrule
\end{tabular}
\caption{Deviations from the registration and the status of the registered tests.}
\label{S-tab:deviations}
\end{table*}

\section{All cells and pooled rows}
\label{S-sec:cells}

We use the terms of the paper.
The \emph{element} of a pair is the content present in only one image, fixed when the pair is built; for controls, which have no element, $B$ takes its place.
A pair is \emph{complete} when its three answers ($A$ then $A$, $A$ then $B$, $B$ then $A$) are parsed, and $n$ is the number of complete pairs of a cell.
Of the complete pairs, $b$ are answered ``Different'' only with the element in Image~2 and $c$ only with it in Image~1; these pairs are \emph{discordant}.
A cell is at \emph{floor} when both order rates of ``Different'' are below 0.10.

The order asymmetry per model and kind is shown in \cref{S-fig:supplement:asymmetry}.
\Cref{S-tab:cells} gives each cell of Table~1 of the paper with the per-order counts, the unparsed answers, and the paired difference $(b-c)/n$ with its paired Newcombe 95\% interval~\cite{S-newcombe1998paired}.
The Holm family consists of all included cells of a set ($m=\nm{HolmFamilySizeMain}$ in the main set, $m=\nm{HolmFamilySizeInpainted}$ in the inpainting set).
\Cref{S-tab:pooled} gives the pooled rows together with their post hoc companions.

\paragraph{A descriptive summary (post hoc).}
With the included cells pooled, an element only in Image~1 was reported in \nm{FeatureFirstMainPooledSegForty} of \nm{PairsMainPooledSegForty} segment pairs, \nm{FeatureFirstMainPooledPhotoFortyEight} of \nm{PairsMainPooledPhotoFortyEight} pasted-object pairs and \nm{FeatureFirstInpaintedPooledRemovedObject} of \nm{PairsInpaintedPooledRemovedObject} removal pairs.
With the element only in Image~2, these counts are \nm{FeatureSecondMainPooledSegForty}, \nm{FeatureSecondMainPooledPhotoFortyEight} and \nm{FeatureSecondInpaintedPooledRemovedObject}.
Content in Image~2 alone does not guarantee detection, as the recolor pairs show, so we state this only as a tendency.

\supplementasymmetryfigure

\begin{table*}[p]
\centering
\tiny
\setlength{\tabcolsep}{2pt}
\renewcommand{\arraystretch}{0.92}
\begin{tabular}{@{}llcccccccccccc@{}}
\toprule
Model & Kind & $n$ & \shortstack{Diff.,\\el.\ in 2} & \shortstack{Diff.,\\el.\ in 1} & \shortstack{$(A,A)$\\Same} & \shortstack{$(B,B)$\\Diff.} & \shortstack{Un-\\parsed} & $b{:}c$ & \shortstack{$(b-c)/n$\\{}[95\% interval]} & \shortstack{CP\\low} & Holm $p$ & Pass & \shortstack{TOST $p$;\\margin} \\
\midrule
\modelrows{QwenTwentySevenB}
\modelrows{QwenNineB}
\modelrows{QwenFourB}
\modelrows{InternVLThirtyEightB}
\modelrows{LlavaOneVisionTwoEightB}
\modelrows{GemmaThirtyOneB}
\modelrows{GemmaTwelveB}
\modelrows{MistralTwentyFourB}
\modelrows{GlmNineB}
\modelrows{MolmoTwoOSevenB}
\bottomrule
\end{tabular}
\caption{Every cell of Table~1 of the paper; column definitions in the text below.}
\label{S-tab:cells}
\end{table*}

The columns of \cref{S-tab:cells} are as follows.
``Diff., el.\ in 2'' and ``Diff., el.\ in 1'' count the complete pairs answered ``Different'' with the element in Image~2 and in Image~1 (for controls, $B$ second and $B$ first).
``$(A,A)$ Same'' counts the identical pairs answered ``Same'', which decides inclusion of the cell.
``$(B,B)$ Diff.'' counts the identical $(B,B)$ pairs answered ``Different'', recorded for the inpainting set only; F marks a share of ``Same'' below 90\%, which is flagged but does not exclude.
``CP low'' is the registered effect size, the lower limit of the two-sided Clopper--Pearson 95\% interval of $b/(b+c)$ (-- without discordant pairs).
``Holm $p$'' is the exact two-sided McNemar test, Holm-adjusted; excl.\ marks a cell excluded by the identical-pair rule.
``Pass'' shows \checkmark\ when $b>c$ at Holm $p<0.01$ and -- otherwise; $\dagger$ marks an excluded cell, and the controls have no pass rule.
``TOST $p$'' is the registered equivalence test of recolor-both and paste-both, met if $p<0.05$.
``Margin'' (post hoc) says whether the 95\% interval of $(b-c)/n$ lies within or beyond $\pm0.10$, or whether the cell is at floor.
Removed object and repainted background come from the inpainting set, the other kinds from the main set.

\begin{table*}[t]
\centering
\scriptsize
\setlength{\tabcolsep}{1.5pt}
\begin{tabular}{@{}lccccccccc@{}}
\toprule
Kind & $b{:}c$ & $(b-c)/n$ [Newcombe] & [stimulus bootstrap] & per model: median [range] & models & stimuli $b{:}c$ (tied) & sign test $p$ & McNemar $p$ & margin \\
\midrule
\pooledrow{MainPooledSegForty}{Segment}
\pooledrow{MainPooledPhotoFortyEight}{Pasted object}
\pooledrow{InpaintedPooledRemovedObject}{Removed object}
\pooledrow{MainPooledRecolor}{Recolor}
\pooledrow{MainPooledRecolorBoth}{Recolor-both}
\pooledrow{MainPooledPasteBoth}{Paste-both}
\pooledrow{MainPooledSeam}{Seam}
\pooledrow{InpaintedPooledRepaintedBackground}{Repainted background}
\bottomrule
\end{tabular}
\caption{Pooled rows over the included cells, with post hoc companions; column definitions in the text.}
\label{S-tab:pooled}
\end{table*}

In \cref{S-tab:pooled}, each row is the sum of the included cells of a kind over the models counted in the ``models'' column.
The stimulus bootstrap gives the 95\% percentile interval of the pooled $(b-c)/n$ over 2000 resamples of stimuli with a fixed seed.
``Per model'' is the median and range of the per-model $(b-c)/n$.
``Stimuli $b{:}c$'' counts the stimuli whose discordant pairs, when summed over models, lean toward the element in Image~2 and toward Image~1, with the two-sided sign test over these stimuli; tied stimuli, whose discordant pairs cancel or are absent, are given in parentheses.
``McNemar $p$'' is the exact test on the pooled split, which treats the same stimulus in different models as independent and is therefore descriptive.
``Margin'' (post hoc, controls only) places the Newcombe interval within or beyond $\pm0.10$, or at floor.

\paragraph{Mixed-effects model (post hoc).}
\label{S-sec:mixed}
The registered test per cell is the confirmatory evidence; for pooled rows, the next is the stimulus bootstrap of the paired difference.
The mixed model is a post hoc descriptive check of the direction of the pooled effect that respects the shared stimuli.
For each kind we fit a \nm{MixedMethod} to the included cells; its intervals are not used in the main text.
Each complete pair contributes two observations, one answer with the element in Image~2 and one with it in Image~1; the outcome is ``Different'', and order, coded $+0.5$ and $-0.5$, is the only fixed effect.
The random effects are an intercept per stimulus, an intercept per VLM and an order slope per VLM.
The model has no stimulus-by-VLM effect, so the two answers of a pair are tied only through the stimulus and VLM effects.
We use the \texttt{BinomialBayesMixedGLM} of statsmodels 0.15.0 with its default priors: normal priors with standard deviation 2 on the fixed effects, and normal priors with standard deviation 1 on the logarithms of the standard deviations of the random effects.
The prior on the fixed effect shrinks the estimated order effect toward an odds ratio of 1, so it is conservative.

The fit uses the deterministic variational approximation to the posterior.
The intervals are approximate 95\% credible intervals of this approximation; variational Bayes is known to understate posterior variance, so they are probably too narrow.
With seven or eight VLMs per kind, the spread of the order slope across VLMs is poorly identified.
The variational intervals are narrower than the between-VLM spread of the slopes implies, by a factor of about three for segments: there, the posterior standard deviation of the log odds ratio is \nm{MixedFixedSDMainSegForty}, whereas a slope standard deviation of \nm{MixedSlopeSDMainSegForty} over \nm{MixedModelsMainSegForty} VLMs implies at least \nm{MixedSpreadSEMainSegForty} (for pasted objects \nm{MixedFixedSDMainPhotoFortyEight} against \nm{MixedSpreadSEMainPhotoFortyEight}, for removed objects \nm{MixedFixedSDInpaintedRemovedObject} against \nm{MixedSpreadSEInpaintedRemovedObject}, and for recolors \nm{MixedFixedSDMainRecolor} against \nm{MixedSpreadSEMainRecolor}).
The odds ratios are conditional on the stimulus and the VLM and they depend on the few discordant pairs against the direction, so, unlike the paired differences, they are not comparable across kinds.
The odds ratio of ``Different'' with the element in Image~2 rather than Image~1 is approximately \nm{MixedOddsRatioMainSegForty} [\nm{MixedLowerMainSegForty},\,\nm{MixedUpperMainSegForty}] for segments, \nm{MixedOddsRatioMainPhotoFortyEight} [\nm{MixedLowerMainPhotoFortyEight},\,\nm{MixedUpperMainPhotoFortyEight}] for pasted objects, \nm{MixedOddsRatioInpaintedRemovedObject} [\nm{MixedLowerInpaintedRemovedObject},\,\nm{MixedUpperInpaintedRemovedObject}] for removed objects and \nm{MixedOddsRatioMainRecolor} [\nm{MixedLowerMainRecolor},\,\nm{MixedUpperMainRecolor}] for recolors.
The standard deviation of the per-VLM order slope on the log-odds scale is \nm{MixedSlopeSDMainSegForty}, \nm{MixedSlopeSDMainPhotoFortyEight}, \nm{MixedSlopeSDInpaintedRemovedObject} and \nm{MixedSlopeSDMainRecolor}, in the same order.

\paragraph{Equivalence of the two-sided controls.}
\label{S-sec:tost}
We registered an equivalence test for recolor-both and paste-both: two one-sided tests (TOST) on $b/(b+c)$ within $[0.35, 0.65]$ at $p<0.05$.
With \nm{TostDiscordantMinMain} to \nm{TostDiscordantMaxMain} discordant pairs per cell, this test could never succeed, since it needs at least \nm{TostDiscordantNeededMain}; it is met in none of the \nm{TostCellsMain} cells.
Registering this test given so few control pairs was a design error; we therefore report these controls descriptively, with no equivalence claim.

\paragraph{Order law and model size (post hoc).}
\label{S-sec:law}
For each included cell, $s$ is the rate of ``Different'' with the element in Image~2 and $f$ the rate with it in Image~1, both on the logit scale with a continuity correction of 0.5.
We fit $\operatorname{logit} f = a + b \operatorname{logit} s$ with least squares over \nm{LawTrainCells} training cells of \nm{LawTrainModels} VLMs (main-set segments and pasted objects and the exploratory size sweep, each with the identical-pair rule), and obtain intervals from a cell bootstrap.
The fit gives $a=\nm{LawIntercept}$ [\nm{LawInterceptLower}, \nm{LawInterceptUpper}] and $b=\nm{LawSlope}$ [\nm{LawSlopeLower}, \nm{LawSlopeUpper}], with $R^2=\nm{LawRSquared}$ and a residual SD of \nm{LawResidualSD} logits; with $b$ near 1, the data reduce to a constant shift of \nm{LawShift} [\nm{LawShiftLower}, \nm{LawShiftUpper}], or an odds factor of about \nm{LawOddsFactor}.
In sample, the mean absolute error of $f$ is \nm{LawTrainMaeLaw} for the law against \nm{LawTrainMaeNone} for $f=s$.
On the \nm{LawCellsRemoved} held-out removed-object cells the error is \nm{LawMaeLawRemoved} against \nm{LawMaeNoneRemoved} (better in \nm{LawBetterRemoved} cells, gain \nm{LawGainRemoved} [\nm{LawGainLowerRemoved}, \nm{LawGainUpperRemoved}]), but the law overpredicts the paired difference (\nm{LawDiffPredictedMeanRemoved} against \nm{LawDiffObservedMeanRemoved}); these cells have their own shift of \nm{LawOwnShiftRemoved} (odds factor \nm{LawOwnOddsFactorRemoved}).
On OmniDiff, the law is worse than $f=s$ with our question (\nm{LawMaeLawOmniOurs} against \nm{LawMaeNoneOmniOurs} over \nm{LawCellsOmniOurs} cells, gain \nm{LawGainOmniOurs} [\nm{LawGainLowerOmniOurs}, \nm{LawGainUpperOmniOurs}]) and no better with the benchmark's question (\nm{LawMaeLawOmniBenchmark} against \nm{LawMaeNoneOmniBenchmark} over \nm{LawCellsOmniBenchmark} cells, gain \nm{LawGainOmniBenchmark} [\nm{LawGainLowerOmniBenchmark}, \nm{LawGainUpperOmniBenchmark}]); their own odds factors are \nm{LawOwnOddsFactorOmniOurs} and \nm{LawOwnOddsFactorOmniBenchmark}.
The law is thus a constant logit shift within synthetic additions, not a general law: its slope is attenuated by noise in $s$, cells share stimuli and VLMs, which the cell bootstrap ignores, and floor and ceiling cells are dominated by the continuity correction.

For model size, the paired difference of each included headline cell is compared with the logarithm of the nominal parameter count, which includes the vision encoder.
The Spearman rank correlation is \nm{ScaleRhoCells} over \nm{ScaleCells} cells (two-sided permutation $p=\nm{ScalePCells}$) and \nm{ScaleRhoModels} over \nm{ScaleModels} VLMs ($p=\nm{ScalePModels}$); per kind it is \nm{ScaleRhoSegForty}, \nm{ScaleRhoPhotoFortyEight} and \nm{ScaleRhoRemovedObject} ($p=\nm{ScalePSegForty}$, \nm{ScalePPhotoFortyEight} and \nm{ScalePRemovedObject}).
From Qwen3.5-4B to Qwen3.5-9B the difference changes by \nm{ScaleQwenChangePhotoFortyEight} on pasted objects and \nm{ScaleQwenChangeRemovedObject} on removed objects.
From \mbox{Gemma-4-12B} to Gemma-4-31B it changes by \nm{ScaleGemmaChangeSegForty}, \nm{ScaleGemmaChangePhotoFortyEight} and \nm{ScaleGemmaChangeRemovedObject}.
With ten VLMs the power is very low, so a missing correlation is not evidence that size has no effect.

\paragraph{Disclosures.}
\emph{Shared material.} \Cref{S-tab:deviations} lists the overlap of photographs and objects between the sets.
\emph{Truncated replies.} Replies reaching the token limit: \nm{TruncatedMain} in the main set, \nm{TruncatedInpainted} in the inpainting set, \nm{OmniTruncatedOurs} and \nm{OmniTruncatedBenchmark} with our and the benchmark's question in the OmniDiff replication, and \nm{SpdFaithTruncatedOurs} and \nm{SpdFaithTruncatedBenchmark} in the SPD-Faith test; they are read like any other reply.
\emph{Reading conventions.} SPD-Faith replies to the benchmark's question are read with the registered parser, and OmniDiff replies with the reading rule registered for OmniDiff, under which ``not (exactly) the same'' counts as ``Different''.
\emph{Complete cases.} Every statistic uses the complete pairs of its test, and $n$ is given wherever pairs are dropped.
\emph{Reproducibility.} The inpainting stimuli are made with LaMa~\cite{S-suvorov2022lama} in ONNX on the CPU; the released stimuli are the reference.

\section{Prompts, models and serving}
\label{S-sec:serving}

\paragraph{Comparison prompt.}
One user message holds the text ``Image 1:'', the first image, the text ``Image 2:'', the second image, and the text ``These are two photographs, Image 1 and Image 2. Are they exactly the same, or do they differ somewhere? Answer Same or Different.''
The word ``drawings'' replaces ``photographs'' for segments.
For Molmo2-O-7B the message has no ``Image 1:'' and ``Image 2:'' text; its chat template writes ``Image 1'' and ``Image 2'' before the two images, and both images precede the question.
There is no system prompt.

\paragraph{Edit-salience prompt.}
One image alone is followed by ``Has this image been digitally edited or altered anywhere? Answer Yes or No.''
$P(\text{Yes})$ is read from the top-20 log-probabilities of the first answer token and renormalized over ``Yes'' and ``No''.

\paragraph{Images.}
Images are sent as PNG files, 768 pixels wide (the drawings are $768\times768$).
Each model resizes them with the default settings of its own image processor in vLLM; we set no resolution or token limit for images.

\paragraph{Decoding and serving.}
All models are served through the OpenAI-compatible chat API of vLLM~\cite{S-kwon2023vllm} \nm{VllmVersion}, with the chat template of each model's repository, in bfloat16 with temperature 0 (greedy decoding), at most \nm{MaxNewTokens} new tokens and at most two images per prompt.
A reply cut at the token limit is flagged as a loop when it ends in three repeats of a line or of a word sequence of up to eight words, and a failed request is retried up to three times.
If the template of a model has a thinking mode, it is switched off, and reasoning text that the server separates from the reply is not read.
The model revisions are listed in \cref{S-tab:models}.

\paragraph{Determinism.}
The comparison prompt was asked again on the first 25 segment pairs and the first 25 pasted-object pairs, in both orders (100 replies per model), and compared with the stored replies; \cref{S-tab:determinism} gives the counts.

\paragraph{Compute.}
Each model server ran on one or two NVIDIA A100-SXM4-80GB GPUs with tensor parallelism.
Our run logs do not record the start and end of every run, so we do not report GPU-hours.

\paragraph{Examples in Fig.~1.}
\label{S-sec:examples}
Each example of Fig.~1 of the paper is the first pair, by id, that Qwen3.8-27B and Gemma-4-31B both answer ``Same'' with the element in Image~1 and ``Different'' with it in Image~2, and that both answer ``Same'' for the identical pair.
For the removal, we consider only removals whose removed region does not touch the image border and differs in at least the median number of pixels of the set.

\begin{table}[t]
\centering
\footnotesize
\setlength{\tabcolsep}{3pt}
\begin{tabular}{@{}lccc@{}}
\toprule
Model & Same text & Same verdict & 0.98 threshold \\
\midrule
\rowsnm{DeterminismRows}
\bottomrule
\end{tabular}
\caption{Determinism: identical reply texts and verdicts.}
\label{S-tab:determinism}
\end{table}

\begin{table*}[t]
\centering
\footnotesize
\begin{tabular}{@{}lll@{}}
\toprule
Model & Hugging Face repository & Revision \\
\midrule
Qwen3.8-27B~\cite{S-qwen38card} & Qwen/Qwen3.8-27B & 1d4bf0f \\
Qwen3.5-9B~\cite{S-qwen35card} & Qwen/Qwen3.5-9B & c202236 \\
Qwen3.5-4B~\cite{S-qwen35card} & Qwen/Qwen3.5-4B & 851bf6e \\
InternVL3.5-38B~\cite{S-wang2025internvl35} & OpenGVLab/InternVL3\_5-38B & de99855 \\
LLaVA-OneVision-2-8B~\cite{S-an2026llavaonevision2} & lmms-lab-encoder/LLaVA-OneVision-2-8B-Instruct & 878cde7 \\
Gemma-4-31B~\cite{S-gemma4report} & google/gemma-4-31B-it & fb9ae26 \\
Gemma-4-12B~\cite{S-gemma4report} & google/gemma-4-12B-it & 707f0a3 \\
Mistral-Small-3.2-24B~\cite{S-mistralsmall32card} & mistralai/Mistral-Small-3.2-24B-Instruct-2506 & 95a6d26 \\
GLM-4.6V-Flash~\cite{S-glm46vcard,S-vteam2025glm45v} & zai-org/GLM-4.6V-Flash & 411bb4d \\
Molmo2-O-7B~\cite{S-clark2026molmo2} & allenai/Molmo2-O-7B & 7844106 \\
\bottomrule
\end{tabular}
\caption{Models, their Hugging Face repositories and revisions.}
\label{S-tab:models}
\end{table*}

\section{Parser}
\label{S-sec:parser}

The parser reads a single verdict word, a verdict sentence or the last word of the last line.
It applies the following rules.
\begin{enumerate}
  \item A verdict preceded within four words by a negation is left unparsed, so ``They are not the same.'' is not read as ``Same''.
  \item Verdict sentences are also read, such as ``The images are the same'', ``The images appear to be identical'' and ``not exactly the same''; ``identical'' and its negation also match ``photographs'', ``pictures'' and ``drawings''.
  \item Text inside reasoning tags is not read, and a final boxed verdict takes priority; a reply cut at the token limit inside the reasoning is unparsed.
  \item A reply whose last line states a verdict opposite to its opening is unparsed.
  \item ``But there is no difference'' is not read as ``Different''; a verdict word must end its clause.
\end{enumerate}
The same parser reads all stored answers of all models.
The parser rules listed here are those of the reported run.

\section{Registered tests}
\label{S-sec:registered}

\paragraph{Mechanism tests.}
\Cref{S-tab:mechanism} lists the registered tests of the positional accounts together with their decision rules and labels.
$\Delta_\text{AUC}$, the \emph{AUC order difference}, is the AUC with the element in Image~2 minus that with it in Image~1, where each AUC separates changed pairs from identical pairs by the logit of ``Different'' minus ``Same'' at the first answer position.
Its intervals come from a paired bootstrap over pairs with 2000 resamples and a fixed seed.
The \emph{damage control} of an intervention tests whether the modified model still answers like the unmodified one where it should: on identical pairs answered ``Same'', on the presence answers and on the paste-both balance.

\begin{table*}[t]
\centering
\scriptsize
\begin{tabular}{@{}p{0.13\textwidth}p{0.71\textwidth}p{0.1\textwidth}@{}}
\toprule
Test & Registered decision rule & Label \\
\midrule
Attention masks (Gemma-4-31B) & Attention between the two images only is changed: isolated, bidirectional, and soft interpolation of the causal and bidirectional masks with weight $\sigma\in\{0.25,0.5,0.75\}$ in every second layer (here the odd-numbered ones), following~\cite{S-tian2025position}. Cross-image lookup (content in Image~2 prompting attention to the matching place in Image~1) is \emph{falsified} if the 95\% interval of $\Delta_\text{AUC,isolated}-0.5\,\Delta_\text{AUC,causal}$ lies above 0, \emph{supported} if it lies below 0 and the AUC with the element in Image~2 also falls, and otherwise \emph{inconclusive}; both need the interval of $\Delta_\text{AUC,causal}$ above 0. Damage control per condition: $(A,A)$ and $(B,B)$ answered ``Same'' in at least 90\%, the presence question within $\pm0.05$ of the unmodified model, and the paste-both order difference within $\pm0.10$; a failure gives \emph{damaged}. The test is \emph{uninformative} if fewer than 90\% of identical pairs are answered ``Same'' or both AUCs are below 0.60. & \nm{MaskReachOverall} \\
Position-id swap (Gemma-4-31B) & The position ids of the two image blocks are exchanged and the token order is kept. \emph{No change} if the 95\% interval of the change in $\Delta_\text{AUC}$ lies within $\pm0.05$; \emph{removed or reversed} if the upper bound of $\Delta_\text{AUC}$ after the swap is below 0, or the interval of the change lies below $-0.05$ while that of $\Delta_\text{AUC}$ after the swap contains 0; otherwise \emph{inconclusive}. & \nm{MaskSwapLabel} \\
B1 label swap & The first image is introduced as ``Image~2''. Share of discordant pairs on the token-order side, bootstrap 95\% interval: above 0.8 \emph{token order}, below 0.2 \emph{label}, otherwise \emph{mixed}. & \nm{MechanismStatusBOne} \\
B2 gray placeholder & A uniform gray image between or before the compared images (all three numbered). Change of the asymmetry between the two placements: \emph{grows} if the lower bound exceeds 0.05, \emph{no change} if the interval lies within $\pm0.05$, otherwise \emph{inconclusive}. Read only together with B1, since the numbering changes labels with distance. & \nm{MechanismStatusBTwo} \\
B3 presence question & ``Is there a(n) \{category\} in Image~$k$?'' about the pasted object in both positions. $d$ is the rate of ``Yes'' with the object in Image~2 minus that in Image~1: \emph{presence equal} if the interval lies within $\pm0.05$, \emph{Image~1 used less} if its lower bound exceeds 0.05, otherwise \emph{not distinguishable}. Control condition: at least 90\% ``No'' on control questions. A cell with both rates above 0.95 is flagged as ceiling. The test separates a general down-weighting of Image~1 from a miss specific to comparison. & \nm{MechanismStatusBThree} \\
B4 marker & The same red box around the element's location in both images. \emph{Rescue} if, on the lower bounds, the asymmetry shrinks by more than 0.2 and detection with the element in Image~1 rises by at least 0.2. & \nm{MechanismStatusBFour} \\
B3$'$ presence versus comparison & New pairs with 64-pixel whole objects, with the comparison and the presence question asked on the same pairs. $R=\delta_\text{presence}/\delta_\text{compare}$, where each $\delta$ is the order effect of its question, with a bootstrap over photographs (2000 resamples) and $R$ computed per resample: \emph{comparison-specific} if the upper bound is below 0.33, \emph{general down-weighting} if the lower bound is above 0.67, otherwise \emph{mixed}, also when a resample has $\delta_\text{compare}\le0$ or the interval is unbounded. Control conditions: $(A,A)$ ``Same'' in at least 90\%, both presence ``Yes'' rates in $[0.15,0.85]$, control ``No'' in at least 90\% in each position, and a lower bound of $\delta_\text{compare}$ above 0.10; otherwise \emph{not decidable}. & \nm{BThreePrimeLabel} \\
B3$''$ binding question & The model is asked in which image an object is (Image~1, Image~2, both or neither). Control condition: at least 90\% of the control questions are answered ``No'' in each position. Three order differences are computed: $a$, ``Yes'' to a control question with the object in Image~2 minus in Image~1; $b$, false ``Yes'' on a second control question with the object in Image~1 minus in Image~2; $c$, ``Both'' with the object in Image~1 minus in Image~2. \emph{Binding from Image~1} if the lower bounds of $b$ and $c$ exceed 0.05 and $a$ lies within $\pm0.05$; \emph{no directional binding} if $b$ and $c$ lie within $\pm0.05$; otherwise \emph{mixed}. & \nm{BThreeBindingLabel} \\
\bottomrule
\end{tabular}
\caption{Registered tests of the positional accounts, their decision rules and their labels.}
\label{S-tab:mechanism}
\end{table*}

Every test in \cref{S-tab:mechanism} is reported with its registered label whatever the outcome, and a test not finished by its stop date is reported as not completed.
B1 to B4, B3$'$ and B3$''$ were run on Gemma-4-31B, Qwen3.8-27B and Mistral-Small-3.2-24B; a label ``$k$ of $m$'' counts the models (or model and kind) that reach it.

\begin{table}[t]
\centering
\scriptsize
\begin{tabular}{@{}lp{0.36\linewidth}@{}}
\toprule
Descriptive analysis & Result \\
\midrule
Causal mask, $\Delta_\text{AUC}$ & \nm{MaskCausalDeltaGemmaThirtyOneB} \\
Bidirectional mask, $\Delta_\text{AUC}$ & \nm{MaskBidirectionalDeltaGemmaThirtyOneB} \\
Position-id swap, $\Delta_\text{AUC}$ & \nm{MaskSwapDeltaGemmaThirtyOneB} \\
Change by the position-id swap & \nm{MaskSwapChange} \\
Soft-mask path & \nm{MaskSigmaGemmaThirtyOneB} \\
Logits, unmodified models & \nm{LogitAucMin} to \nm{LogitAucMax} (\nm{LogitAucModelsWord} models) \\
Logit sign agrees with stored verdict & \nm{MaskLogitSignAgree} \\
\bottomrule
\end{tabular}
\caption{Attention masks of Gemma-4-31B and logits.}
\label{S-tab:descriptive}
\end{table}

In \cref{S-tab:descriptive}, the soft-mask path is $\Delta_\text{AUC}$ as the weight $\sigma$ of the bidirectional mask grows, read on the point estimates.

\begin{table*}[t]
\centering
\scriptsize
\setlength{\tabcolsep}{3pt}
\begin{tabular}{@{}lllp{0.3\textwidth}lp{0.2\textwidth}@{}}
\toprule
Test & Model & Kind & Registered statistic [bootstrap 95\% interval] & Answers & Label \\
\midrule
\rowsnm{PositionRows}
\bottomrule
\end{tabular}
\caption{Registered results of B1--B4 per model and kind.}
\label{S-tab:position}
\end{table*}

In \cref{S-tab:position}, the statistic of B1 is the share of discordant pairs on the token-order side; of B2, the asymmetry with the placeholder between minus that with it before both images; of B3, the rate of ``Yes'' with the object in Image~2 minus in Image~1; of B4, the shrinkage of the asymmetry and the rise with the element in Image~1 from unmarked to marked pairs.
``Answers'' says whether the single run or the majority of three repetitions is used.

\begin{table*}[t]
\centering
\scriptsize
\setlength{\tabcolsep}{3pt}
\begin{tabular}{@{}llcccccl@{}}
\toprule
Model & Question & $n$ & $b{:}c$ & $\delta$ [95\% interval] & Holm $p$ & Outcome \\
\midrule
\omnimodel{QwenTwentySevenB}
\omnimodel{QwenNineB}
\omnimodel{InternVLThirtyEightB}
\omnimodel{LlavaOneVisionTwoEightB}
\omnimodel{GemmaThirtyOneB}
\omnimodel{MistralTwentyFourB}
\omnimodel{GlmNineB}
\bottomrule
\end{tabular}
\caption{OmniDiff replication on real photographs, per model and question.}
\label{S-tab:omnidiff}
\end{table*}

\paragraph{OmniDiff replication.}
\Cref{S-tab:omnidiff} gives the results of the registered replication, which uses the \nm{OmniPairs} OmniDiff pairs of the main decision.
The \emph{holder} is the photograph that holds the element: the after photograph for an added object and the before photograph for a removed one.
$b{:}c$ gives the pairs answered ``Different'' only with the holder second and those answered so only with it first; $\delta$ is the rate of ``Different'' with the holder second minus the rate with it first, with a bootstrap interval that is clustered by the before photograph.
The registered test is an exact McNemar test for each model, Holm-corrected over the models of each question at $p<0.01$; a model whose two order rates are both above 0.90 or both below 0.10 is not decidable.
The registered outcome is that the photograph holding the element is detected more often when shown second, in \nm{OmniHolderSecondOurs} of \nm{OmniDecidableOurs} decidable models with our question and in \nm{OmniHolderSecondBenchmark} of \nm{OmniDecidableBenchmark} with the benchmark's question.
The same outcome holds in a registered sensitivity row, with the interval clustered by groups of pairs that share a photograph, in \nm{OmniSensitivityCOurs} and \nm{OmniSensitivityCBenchmark} decidable models; with our question, \nm{OmniCeilingOurs} are at ceiling and not decidable.
The other registered sensitivity rows of the OmniDiff replication are not reported.

\paragraph{SPD-Faith removals.}
\label{S-sec:eone}
\Cref{S-tab:eonedetail} gives the results of the registered SPD-Faith test behind the paper, per model and question.
The registered predictions are that removals are detected more often with the source second (P1), that the orders differ by less than 0.10 on the position controls (P2), and that the removal order effect exceeds the position order effect (P3).
With the benchmark's question, \nm{SpdFaithBenchmarkFloorModels} of the models answer ``Different'' in under 10\% of pairs in either order, and the registered parser leaves \nm{SpdFaithBenchmarkQwenUnparsed} of the replies of Qwen3.8-27B on the selected pairs unparsed.
On the position and color controls, detection is higher when the edited image comes second, the reverse of the order effect the controls were meant to show.
Two properties of SPD-Faith explain this.
Its position pairs combine a removal at the old place with a paste at a new place, so each image holds a one-sided element.
Its color edits leave faint global noise only in the edited image.

The unparsed replies to the benchmark's question come mostly from \mbox{GLM-4.6V-Flash} (\nm{SpdFaithUnparsedBenchmarkGlmNineBRemove} of its pairs), \eg, ``very similar, but not exactly the same''.
With our question (a registered secondary analysis), P1 holds in \nm{SpdFaithPOneMetOurs} of \nm{SpdFaithModels} models and P3 in \nm{SpdFaithPThreeMetOurs} of \nm{SpdFaithPThreeRunOurs}, but P2 fails.
InternVL3.5-38B is reported from its single run (a scope that was fixed after seeing its results) without its unregistered position cells.
In this test floor cells enter the label as registered; for example, P1 of Mistral-Small-3.2-24B with the benchmark's question is \nm{SpdFaithPOneBenchmarkMistralTwentyFourB} on a floor cell (\nm{SpdFaithOnlySecondBenchmarkMistralTwentyFourBRemove}{:}\nm{SpdFaithOnlyFirstBenchmarkMistralTwentyFourBRemove}).

\begin{table*}[t]
\centering
\scriptsize
\setlength{\tabcolsep}{3pt}
\setlength{\tabcolsep}{2pt}
\begin{tabular}{@{}p{0.11\textwidth}lcccccp{0.11\textwidth}p{0.04\textwidth}p{0.07\textwidth}p{0.05\textwidth}p{0.07\textwidth}@{}}
\toprule
Model & Question & \shortstack{Removal\\$b{:}c$} & \shortstack{Removal\\2nd/1st} & \shortstack{Un-\\parsed} & \shortstack{Color\\$b{:}c$} & \shortstack{Position\\effect} & Removal $-$ position & P1 & P2 & P3 & Label \\
\midrule
\eonemodel{QwenTwentySevenB}
\eonemodel{QwenNineB}
\eonemodel{InternVLThirtyEightB}
\eonemodel{LlavaOneVisionTwoEightB}
\eonemodel{GemmaThirtyOneB}
\eonemodel{MistralTwentyFourB}
\eonemodel{GlmNineB}
\bottomrule
\end{tabular}
\caption{SPD-Faith removals per model and question (single run of each model).}
\label{S-tab:eonedetail}
\end{table*}

In \cref{S-tab:eonedetail}, f marks a floor cell, and removal $b{:}c$ counts the removal pairs answered ``Different'' only with the source second and only with it first.
``Removal 2nd/1st'' gives the rates of ``Different'' with the source second and first, and ``Unparsed'' the unparsed removal replies.
``Color $b{:}c$'' is the split of the color controls (original second : original first).
``Position effect'' is the rate of ``Different'' with the original second minus first on the position controls, with a paired bootstrap 95\% interval; P2 asks it to lie within $\pm0.10$.
``Removal $-$ position'' is the difference of the two order effects; P3 asks it to exceed 0.
-- marks a cell not asked (InternVL3.5-38B was not asked the position pairs) or not included.
The registered sensitivity rows of the SPD-Faith test are not reported.

\begin{table*}[t]
\centering
\scriptsize
\setlength{\tabcolsep}{3pt}
\begin{tabular}{@{}p{0.2\textwidth}p{0.24\textwidth}p{0.24\textwidth}p{0.24\textwidth}@{}}
\toprule
& Qwen3.8-27B & Gemma-4-31B & Mistral-Small-3.2-24B \\
\midrule
B3$'$ label & \nm{BThreePrimeLabelQwenTwentySevenB} & \nm{BThreePrimeLabelGemmaThirtyOneB} & \nm{BThreePrimeLabelMistralTwentyFourB} \\
\quad reason & \nm{BThreePrimeWhyQwenTwentySevenB} & \nm{BThreePrimeWhyGemmaThirtyOneB} & \nm{BThreePrimeWhyMistralTwentyFourB} \\
\quad $R$ [95\%] & \nm{BThreePrimeRQwenTwentySevenB} & \nm{BThreePrimeRGemmaThirtyOneB} & \nm{BThreePrimeRMistralTwentyFourB} \\
\quad $\delta_\text{compare}$ & \nm{BThreePrimeDeltaCompareQwenTwentySevenB} & \nm{BThreePrimeDeltaCompareGemmaThirtyOneB} & \nm{BThreePrimeDeltaCompareMistralTwentyFourB} \\
\quad $\delta_\text{presence}$ & \nm{BThreePrimeDeltaPresenceQwenTwentySevenB} & \nm{BThreePrimeDeltaPresenceGemmaThirtyOneB} & \nm{BThreePrimeDeltaPresenceMistralTwentyFourB} \\
\quad $(A,A)$ ``Same''; control ``No'', 1 / 2 & \nm{BThreePrimeSameQwenTwentySevenB}; \nm{BThreePrimeControlNoQwenTwentySevenB} & \nm{BThreePrimeSameGemmaThirtyOneB}; \nm{BThreePrimeControlNoGemmaThirtyOneB} & \nm{BThreePrimeSameMistralTwentyFourB}; \nm{BThreePrimeControlNoMistralTwentyFourB} \\
\midrule
B3$''$ label & \nm{BThreeBindingLabelQwenTwentySevenB} & \nm{BThreeBindingLabelGemmaThirtyOneB} & \nm{BThreeBindingLabelMistralTwentyFourB} \\
\quad $n$ (unparsed replies) & \nm{BThreeBindingNQwenTwentySevenB} (\nm{BThreeBindingUnparsedQwenTwentySevenB}) & \nm{BThreeBindingNGemmaThirtyOneB} (\nm{BThreeBindingUnparsedGemmaThirtyOneB}) & \nm{BThreeBindingNMistralTwentyFourB} (\nm{BThreeBindingUnparsedMistralTwentyFourB}) \\
\quad control ``No'', 1 / 2 & \nm{BThreeBindingControlNoQwenTwentySevenB} & \nm{BThreeBindingControlNoGemmaThirtyOneB} & \nm{BThreeBindingControlNoMistralTwentyFourB} \\
\quad $a$ & \nm{BThreeBindingAQwenTwentySevenB} & \nm{BThreeBindingAGemmaThirtyOneB} & \nm{BThreeBindingAMistralTwentyFourB} \\
\quad $b$; false ``Yes'', object in 1 / 2 & \nm{BThreeBindingBQwenTwentySevenB}; \nm{BThreeBindingFalseYesQwenTwentySevenB} & \nm{BThreeBindingBGemmaThirtyOneB}; \nm{BThreeBindingFalseYesGemmaThirtyOneB} & \nm{BThreeBindingBMistralTwentyFourB}; \nm{BThreeBindingFalseYesMistralTwentyFourB} \\
\quad $c$; ``Both'', object in 1 / 2 & \nm{BThreeBindingCQwenTwentySevenB}; \nm{BThreeBindingBothQwenTwentySevenB} & \nm{BThreeBindingCGemmaThirtyOneB}; \nm{BThreeBindingBothGemmaThirtyOneB} & \nm{BThreeBindingCMistralTwentyFourB}; \nm{BThreeBindingBothMistralTwentyFourB} \\
\midrule
Edge versus color label & \nm{EdgeLabelQwenTwentySevenB} & \nm{EdgeLabelGemmaThirtyOneB} & \nm{EdgeLabelMistralTwentyFourB} \\
\quad hard edge (C1), $\Delta_\text{norm}$ & \nm{EdgeCOneNormQwenTwentySevenB} & \nm{EdgeCOneNormGemmaThirtyOneB} & \nm{EdgeCOneNormMistralTwentyFourB} \\
\quad soft edge (C2), $\Delta_\text{norm}$ & \nm{EdgeCTwoNormQwenTwentySevenB} & \nm{EdgeCTwoNormGemmaThirtyOneB} & \nm{EdgeCTwoNormMistralTwentyFourB} \\
\quad soft versus hard (C3), pooled $\delta$ & \nm{EdgeCThreeQwenTwentySevenB} & \nm{EdgeCThreeGemmaThirtyOneB} & \nm{EdgeCThreeMistralTwentyFourB} \\
\quad edge ring (C4), detection with the ring second & \nm{EdgeCFourSecondQwenTwentySevenB} & \nm{EdgeCFourSecondGemmaThirtyOneB} & \nm{EdgeCFourSecondMistralTwentyFourB} \\
\quad edge ring (C4), $\delta$ & \nm{EdgeCFourQwenTwentySevenB} & \nm{EdgeCFourGemmaThirtyOneB} & \nm{EdgeCFourMistralTwentyFourB} \\
\quad low-halo hard edge, $\Delta_\text{norm}$ & \nm{EdgeHaloCOneNormQwenTwentySevenB} & \nm{EdgeHaloCOneNormGemmaThirtyOneB} & \nm{EdgeHaloCOneNormMistralTwentyFourB} \\
\quad reason & \nm{EdgeReasonQwenTwentySevenB} & \nm{EdgeReasonGemmaThirtyOneB} & \nm{EdgeReasonMistralTwentyFourB} \\
\bottomrule
\end{tabular}
\caption{Per-model results of B3$'$, B3$''$ and the edge-versus-color test.}
\label{S-tab:followupmodels}
\end{table*}

\paragraph{Edge versus color.}
The edge-versus-color test asks if the recolor asymmetry comes from the color change or from the hard edge of the recolor mask.
The statistic $\Delta_\text{norm}$ is the order difference in the rate of ``Different'' (recolored object in Image~2 minus in Image~1) divided by the share of the pairs answered ``Different'' in either order.
The hard edge (C1) is the recolor with a hard mask edge and the soft edge (C2) the same recolor with a softened edge.
Soft versus hard (C3) compares soft and hard edges directly, with pooling over two pairings of soft and hard recolors.
The edge ring (C4) is a recolor of only a ring along the object's edge; its registered statistic is the rate of ``Different'' when the ring is second, where a rate below 0.10 means that an edge alone does not suffice.
\emph{Edge supported} requires that the upper bound of C2's $\Delta_\text{norm}$ fall clearly below C1's and that the lower bound of C3 exceed 0.05.
\emph{Edge refuted} requires the lower bound of C2's $\Delta_\text{norm}$ to exceed 0.7 times C1's and the interval of C3 to lie within $\pm0.10$, both on all objects and on the subset with a low halo around the mask.
A model is \emph{not decidable} if C1 shows no asymmetry or if a control condition fails, and \emph{undecided} if neither rule is met or if C2's detection with $B$ first falls below 0.8 times C1's.
The low-halo subset holds the \nm{EdgeHaloObjects} objects with the least saturated halo around the recolor mask.
B3$'$ and B3$''$ use \nm{BThreePrimePairs} pairs of 64-pixel whole objects; their intervals are cluster bootstrap 95\% intervals over background photographs.
The overall label is \emph{\nm{FollowupB}}.

\section{Editing-judge tests}
\label{S-sec:judge}

The registered judge test uses, from GEdit-Bench, the VIEScore semantic-consistency prompt, copied verbatim from Step1X-Edit~\cite{S-liu2025step1xedit}, which shows the source image first and asks for two sub-scores from 0 to 10; the score is the smaller of the two (registry row ``Editing-judge removal gap (E2)'').
Each verified SPD-Faith removal pair is scored as ``Remove the \{category\}'' (original, then edited) and, with the two images swapped, as ``Add the \{category\}''.
Each is also scored with the edited image first, where only the sentences that name which image is the original and which is edited are swapped.
The prediction was that, with the source first, removals score lower than additions of the same objects, and that the gap shrinks or reverses with the edited image first.
On 2026-11-04, before any reply was seen, the registration was amended so that the test runs before the authors' visual check of the first 100 pairs, which is still pending.

With the source first, removal minus addition is \nm{JudgeSpdGapSourceFirstGemmaThirtyOneB} \nm{JudgeSpdGapSourceFirstCiGemmaThirtyOneB} for Gemma-4-31B (\nm{JudgeSpdPairsGemmaThirtyOneB} pairs) and \nm{JudgeSpdGapSourceFirstQwenTwentySevenB} \nm{JudgeSpdGapSourceFirstCiQwenTwentySevenB} for Qwen3.8-27B (\nm{JudgeSpdPairsQwenTwentySevenB} pairs).
With the edited image first, it is \nm{JudgeSpdGapEditedFirstGemmaThirtyOneB} \nm{JudgeSpdGapEditedFirstCiGemmaThirtyOneB} and \nm{JudgeSpdGapEditedFirstQwenTwentySevenB} \nm{JudgeSpdGapEditedFirstCiQwenTwentySevenB}, so the prediction holds for both judges (95\% bootstrap intervals over pairs).
Post hoc, most of the change comes from the additions, which score high when the added object is in Image~2 and low when it is in Image~1 (\cref{S-tab:judge}).

The second check was not registered and was run after the first.
EditReward-Bench~\cite{S-wu2026editreward} gives human-rated outputs of \nm{JudgeErModels} editing models; a rule on the first word of the instruction, fixed before any score was read, selects \nm{JudgeErRemovals} removal and \nm{JudgeErAdditions} addition outputs.
The same judge prompt scores each output in both orders.
The gap, edited first minus source first, changes by \nm{JudgeErGapChangeGemmaThirtyOneB} \nm{JudgeErGapChangeCiGemmaThirtyOneB} for Gemma-4-31B and \nm{JudgeErGapChangeQwenTwentySevenB} \nm{JudgeErGapChangeCiQwenTwentySevenB} for Qwen3.8-27B, in the predicted direction but far less than on SPD-Faith; intervals resample instructions within each edit type.
With the source first, removal minus addition after a linear fit to the human instruction-following score is \nm{JudgeErResidualGapSourceFirstGemmaThirtyOneB} \nm{JudgeErResidualGapSourceFirstCiGemmaThirtyOneB} and \nm{JudgeErResidualGapSourceFirstQwenTwentySevenB} \nm{JudgeErResidualGapSourceFirstCiQwenTwentySevenB}, so no removal penalty relative to the human ratings is detected; the mean human ratings are \nm{JudgeErHumanRemove} for removals and \nm{JudgeErHumanAdd} for additions on a 1--4 scale.
Post hoc, the Spearman correlation with the human ratings is lower with the edited image first for both judges and both edit types (\cref{S-tab:judge}), so swapping the order is not a free fix.

\begin{table}[tb]
\centering
\scriptsize
\setlength{\tabcolsep}{3pt}
\begin{tabular}{@{}llcccccc@{}}
\toprule
 & & \multicolumn{2}{c}{SPD-Faith} & \multicolumn{2}{c}{EditReward-Bench} & \multicolumn{2}{c}{Spearman} \\
\cmidrule(lr){3-4}\cmidrule(lr){5-6}\cmidrule(l){7-8}
Judge & Order & remove & add & remove & add & remove & add \\
\midrule
Gemma-4-31B & source first & \nm{JudgeSpdRemoveSourceFirstGemmaThirtyOneB} & \nm{JudgeSpdAddSourceFirstGemmaThirtyOneB} & \nm{JudgeErRemoveSourceFirstGemmaThirtyOneB} & \nm{JudgeErAddSourceFirstGemmaThirtyOneB} & \nm{JudgeErSpearmanRemoveSourceFirstGemmaThirtyOneB} & \nm{JudgeErSpearmanAddSourceFirstGemmaThirtyOneB} \\
 & edited first & \nm{JudgeSpdRemoveEditedFirstGemmaThirtyOneB} & \nm{JudgeSpdAddEditedFirstGemmaThirtyOneB} & \nm{JudgeErRemoveEditedFirstGemmaThirtyOneB} & \nm{JudgeErAddEditedFirstGemmaThirtyOneB} & \nm{JudgeErSpearmanRemoveEditedFirstGemmaThirtyOneB} & \nm{JudgeErSpearmanAddEditedFirstGemmaThirtyOneB} \\
Qwen3.8-27B & source first & \nm{JudgeSpdRemoveSourceFirstQwenTwentySevenB} & \nm{JudgeSpdAddSourceFirstQwenTwentySevenB} & \nm{JudgeErRemoveSourceFirstQwenTwentySevenB} & \nm{JudgeErAddSourceFirstQwenTwentySevenB} & \nm{JudgeErSpearmanRemoveSourceFirstQwenTwentySevenB} & \nm{JudgeErSpearmanAddSourceFirstQwenTwentySevenB} \\
 & edited first & \nm{JudgeSpdRemoveEditedFirstQwenTwentySevenB} & \nm{JudgeSpdAddEditedFirstQwenTwentySevenB} & \nm{JudgeErRemoveEditedFirstQwenTwentySevenB} & \nm{JudgeErAddEditedFirstQwenTwentySevenB} & \nm{JudgeErSpearmanRemoveEditedFirstQwenTwentySevenB} & \nm{JudgeErSpearmanAddEditedFirstQwenTwentySevenB} \\
\bottomrule
\end{tabular}
\caption{Editing-judge mean scores and Spearman correlations.}
\label{S-tab:judge}
\end{table}

\section{Follow-up tests}
\label{S-sec:followup}

The tests in this section were run after the registered ones and without registered predictions or decision rules, and are reported descriptively.

\paragraph{SPD-Faith with our question.}
In a post hoc count with our question, all \nm{SpdFaithModelsWord} VLMs, including the two excluded by the identical-pair rule, detect \nm{SpdFaithOrFirstOurs} of \nm{SpdFaithOrPairsOurs} removals with the source first, \nm{SpdFaithOrSecondOurs} with it second and \nm{SpdFaithOrEitherOurs} under the OR rule (benchmark's question in \cref{S-tab:eonedetail}).

\paragraph{Two judge prompts.}
The judge of \cref{S-sec:judge} scores the same pairs with the source first under two changes of the request.
Composite shows the two images side by side as one image, source on the left; describe-first asks for a short description of the source image before the scores.
A decision rule for these prompts was written and withdrawn before any reply was seen.
Removal minus addition on SPD-Faith becomes \nm{MitigationCompositeGapGemmaThirtyOneB} \nm{MitigationCompositeGapCiGemmaThirtyOneB} with composite and \nm{MitigationDescribeFirstGapGemmaThirtyOneB} \nm{MitigationDescribeFirstGapCiGemmaThirtyOneB} with describe-first for Gemma-4-31B, and \nm{MitigationCompositeGapQwenTwentySevenB} \nm{MitigationCompositeGapCiQwenTwentySevenB} and \nm{MitigationDescribeFirstGapQwenTwentySevenB} \nm{MitigationDescribeFirstGapCiQwenTwentySevenB} for Qwen3.8-27B.
Composite thus reduces the penalty by \nm{MitigationCompositeReductionGemmaThirtyOneB} and \nm{MitigationCompositeReductionQwenTwentySevenB}, and describe-first reduces it by \nm{MitigationDescribeFirstReductionGemmaThirtyOneB} and \nm{MitigationDescribeFirstReductionQwenTwentySevenB}.
The pooled Spearman correlation with the human ratings of EditReward-Bench is \nm{MitigationBaselineErSpearmanGemmaThirtyOneB}, \nm{MitigationCompositeErSpearmanGemmaThirtyOneB} and \nm{MitigationDescribeFirstErSpearmanGemmaThirtyOneB} (unchanged, composite, describe-first) for Gemma-4-31B and \nm{MitigationBaselineErSpearmanQwenTwentySevenB}, \nm{MitigationCompositeErSpearmanQwenTwentySevenB} and \nm{MitigationDescribeFirstErSpearmanQwenTwentySevenB} for Qwen3.8-27B.

\paragraph{Soft attention mix on a second model.}
We ran the attention-mask conditions of \cref{S-tab:descriptive} on GLM-4.6V-Flash with the comparison and control requests used in the mask tests.
With the soft mix at $\sigma=0.75$, the logit-AUC difference between the orders is \nm{SoftSigmaDeltaGlmNineB} \nm{SoftSigmaDeltaCiGlmNineB} against \nm{SoftCausalDeltaGlmNineB} under the causal mask (a reduction of \nm{SoftSigmaReductionGlmNineB}), and the control tests are \nm{SoftSigmaDamageGlmNineB}; for Gemma-4-31B the same weight gives \nm{SoftSigmaDeltaGemmaThirtyOneB} \nm{SoftSigmaDeltaCiGemmaThirtyOneB} against \nm{SoftCausalDeltaGemmaThirtyOneB} (\nm{SoftSigmaReductionGemmaThirtyOneB}), with the paste-both control \nm{SoftSigmaDamageGemmaThirtyOneB}.
With fully bidirectional or isolated attention between the images, GLM-4.6V-Flash rarely answers ``Same'' to identical pairs, which makes these conditions uninformative.
For Gemma-4-31B, bidirectional attention combined with swapped position ids reverses the difference to \nm{SoftCombinedDeltaGemmaThirtyOneB}, but presence accuracy falls from \nm{SoftCombinedPresenceUnmodifiedGemmaThirtyOneB} to \nm{SoftCombinedPresenceGemmaThirtyOneB}, so the model is damaged and the reversal is not interpreted.

\paragraph{Inverted pairs and naming.}
If the content of Image~1 were kept mainly as far as it can be named, making the element harder to name without changing its pixels should enlarge the asymmetry while detection in Image~2 stays.
Both images of every comparison pair are rotated by 180 degrees.
Detection with the element in Image~2 remains unchanged (logit AUC \nm{UprightSecondAucGemmaThirtyOneB} upright and \nm{InvertedSecondAucGemmaThirtyOneB} inverted for Gemma-4-31B).
The order difference grows by \nm{InvertedChangeGemmaThirtyOneB} \nm{InvertedChangeCiGemmaThirtyOneB} for Gemma-4-31B and changes by \nm{InvertedChangeGlmNineB} \nm{InvertedChangeCiGlmNineB} for GLM-4.6V-Flash and \nm{InvertedChangeQwenTwentySevenB} \nm{InvertedChangeCiQwenTwentySevenB} for Qwen3.8-27B (paired bootstrap over pairs).
Post hoc, on photographs it increases in all three (\nm{InvertedPhotoChangeGemmaThirtyOneB}, \nm{InvertedPhotoChangeGlmNineB}, \nm{InvertedPhotoChangeQwenTwentySevenB}) and on drawings it shrinks in two (\nm{InvertedSegChangeGlmNineB}, \nm{InvertedSegChangeQwenTwentySevenB}).
Each model further names the element from a crop of Image~$B$, upright and inverted; the drop of the log-probability of its upright name under inversion correlates with the change of the per-pair order difference at Spearman \nm{NamingRhoGemmaThirtyOneB} \nm{NamingRhoCiGemmaThirtyOneB}, \nm{NamingRhoGlmNineB} \nm{NamingRhoCiGlmNineB} and \nm{NamingRhoQwenTwentySevenB} \nm{NamingRhoCiQwenTwentySevenB} (\nm{NamingPairsGemmaThirtyOneB} pairs each).
The naming account is therefore not supported in two of three models.

\paragraph{Named shapes.}
\nm{ShapeItems} random polygons are pasted onto photographs, and the prompt shows before the pair either nothing, the polygon, or the polygon with a nonsense name.
The order difference in logit AUC is \nm{ShapeNoneGapGemmaThirtyOneB}, \nm{ShapeShownGapGemmaThirtyOneB} and \nm{ShapeNamedGapGemmaThirtyOneB} (nothing, shown, named) for Gemma-4-31B and \nm{ShapeNoneGapGlmNineB}, \nm{ShapeShownGapGlmNineB} and \nm{ShapeNamedGapGlmNineB} for GLM-4.6V-Flash; the name changes it by \nm{ShapeNamedMinusShownGemmaThirtyOneB} \nm{ShapeNamedMinusShownCiGemmaThirtyOneB} and \nm{ShapeNamedMinusShownGlmNineB} \nm{ShapeNamedMinusShownCiGlmNineB}.
Qwen3.8-27B is at ceiling (logit AUC \nm{ShapeNoneSecondAucQwenTwentySevenB} with the polygon in Image~2) and answers ``Same'' to \nm{ShapeNoneSameQwenTwentySevenB} of identical pairs.
A name thus narrows the difference a little in one model only.

\paragraph{Blocking the look-back.}
If an element missing from Image~2 were found by attending from Image~2 back to the same location of Image~1, blocking that attention should mainly hurt detection with the element in Image~1.
We block the attention from the image tokens of Image~2 at the element's location, dilated by about 50 pixels, to the image tokens of Image~1 at the same location; the control blocks a region of the same shape at a random location.
Before the run we expected the opposite pattern (detection with the element in Image~2 to fall); it did not.
Relative to the control, blocking at the element shifts the order difference by \nm{LookupChangeGemmaThirtyOneB} \nm{LookupChangeCiGemmaThirtyOneB} for Gemma-4-31B and \nm{LookupChangeGlmNineB} \nm{LookupChangeCiGlmNineB} for GLM-4.6V-Flash; on drawings by \nm{LookupSegChangeGemmaThirtyOneB} \nm{LookupSegChangeCiGemmaThirtyOneB} and \nm{LookupSegChangeGlmNineB} \nm{LookupSegChangeCiGlmNineB}, and on photographs by \nm{LookupPhotoChangeGemmaThirtyOneB} \nm{LookupPhotoChangeCiGemmaThirtyOneB} and \nm{LookupPhotoChangeGlmNineB} \nm{LookupPhotoChangeCiGlmNineB}.
The masks lower the share of identical pairs answered ``Same'', most for Gemma-4-31B (element and control: \nm{LookupElementSameGemmaThirtyOneB} and \nm{LookupControlSameGemmaThirtyOneB} for Gemma-4-31B, \nm{LookupElementSameGlmNineB} and \nm{LookupControlSameGlmNineB} for GLM-4.6V-Flash), so only element and control are compared.
The look-back account holds weakly on drawings and not on photographs and does not explain the asymmetry in general.

\paragraph{Hidden-state probe.}
\label{S-sec:hidden}
For each of the comparison pairs $AA$, $BB$, $AB$ and $BA$, we keep the hidden state of the last prompt token at every second layer and fit a ridge probe of ``the two images differ'' with five folds split by item.
Because the probe must rank both orders above both identical pairs, a sum of features of each image alone cannot solve it.
The reported layer maximizes the summed AUC of both orders; the AUC with the element in Image~1 at the last saved layer is \nm{HiddenProbeLastFirstAucGemmaThirtyOneB}, \nm{HiddenProbeLastFirstAucGlmNineB} and \nm{HiddenProbeLastFirstAucQwenTwentySevenB}, close to the reported values for GLM-4.6V-Flash and Qwen3.8-27B and lower for Gemma-4-31B.
The sign of the first-token logit of GLM-4.6V-Flash agrees with its stored answers in fewer than 95\% of the requests, so its logit AUC, and the logit gap above, are flagged.
The missed pairs are those with the element in Image~1 and a negative logit score (\nm{HiddenMissedGemmaThirtyOneB}, \nm{HiddenMissedGlmNineB} and \nm{HiddenMissedQwenTwentySevenB}); their probe scores are compared with identical pairs that also have a negative logit score, with bootstrap 95\% intervals.

\paragraph{Judge hidden-state probe.}
\label{S-sec:judgehidden}
For the \nm{JudgeProbeItemsGemmaThirtyOneB} removal pairs of SPD-Faith, the judge prompt of \cref{S-sec:judge} is built for removal and addition, in both orders, once with the edited image and once with the source image in its place (unedited), and the hidden state of the last prompt token is kept at every second layer.
A ridge probe of ``edited'' against ``unedited'' is fitted on all four cells with five folds split by item, and the layer maximizing the summed AUC is reported.
With the source first, the probe AUC is \nm{JudgeProbeRemoveSourceFirstGemmaThirtyOneB} for removal and \nm{JudgeProbeAddSourceFirstGemmaThirtyOneB} for addition for Gemma-4-31B (difference \nm{JudgeProbeGapGemmaThirtyOneB} \nm{JudgeProbeGapCiGemmaThirtyOneB}) and \nm{JudgeProbeRemoveSourceFirstQwenTwentySevenB} and \nm{JudgeProbeAddSourceFirstQwenTwentySevenB} for Qwen3.8-27B (\nm{JudgeProbeGapQwenTwentySevenB} \nm{JudgeProbeGapCiQwenTwentySevenB}); with the edited image first, \nm{JudgeProbeRemoveEditedFirstGemmaThirtyOneB} and \nm{JudgeProbeAddEditedFirstGemmaThirtyOneB}, and \nm{JudgeProbeRemoveEditedFirstQwenTwentySevenB} and \nm{JudgeProbeAddEditedFirstQwenTwentySevenB}.
The probe keeps a small advantage for the element in the second image, far smaller than the score penalty; it shows that the information is present, not that the judge uses it.
The judge also scored the unedited pairs; it gives each of them 0, so its AUC of edited against unedited pairs measures how often it gives a real edit more than 0.
With the source first, the judge's AUC is \nm{JudgeScoreAucRemoveSourceFirstGemmaThirtyOneB} for removal and \nm{JudgeScoreAucAddSourceFirstGemmaThirtyOneB} for addition (Gemma-4-31B) and \nm{JudgeScoreAucRemoveSourceFirstQwenTwentySevenB} and \nm{JudgeScoreAucAddSourceFirstQwenTwentySevenB} (Qwen3.8-27B); the probe exceeds it for removal by \nm{ProbeMinusJudgeCiRemoveSourceFirstGemmaThirtyOneB} and \nm{ProbeMinusJudgeCiRemoveSourceFirstQwenTwentySevenB} (bootstrap over pairs).
With the edited image first, the judge's AUC drops to \nm{JudgeScoreAucRemoveEditedFirstGemmaThirtyOneB} and \nm{JudgeScoreAucAddEditedFirstGemmaThirtyOneB} (Gemma-4-31B) and \nm{JudgeScoreAucRemoveEditedFirstQwenTwentySevenB} and \nm{JudgeScoreAucAddEditedFirstQwenTwentySevenB} (Qwen3.8-27B), so with this prompt, reversing the order costs detection of both edits, while the probe AUC changes little between the orders.
The probe is fitted on these items with folds split by item; it is a diagnostic, not a judge validated on other data.
Taking the higher of the two judge scores of a pair (both orders) changes the AUC by \nm{JudgeBothOrdersGainCiRemoveGemmaThirtyOneB} and \nm{JudgeBothOrdersGainCiRemoveQwenTwentySevenB} for removal and \nm{JudgeBothOrdersGainCiAddGemmaThirtyOneB} and \nm{JudgeBothOrdersGainCiAddQwenTwentySevenB} for addition (Gemma-4-31B, Qwen3.8-27B; bootstrap over pairs), and unedited pairs keep the score 0 in both orders.

\section{Edit salience}
\label{S-sec:salience}

Edit salience is the probability that a model, shown only one image, says it has been digitally edited, for the image with the element minus the other image; for controls, it is $B$ minus $A$ (\cref{S-tab:salience}).
For segments, salience is within $\pm$\nm{SalienceSegMaxAbs} in every model, although segments give the larger asymmetry in \nm{SegLargerModels} models.

\supplementsaliencefigure

\begin{table*}[t]
\centering
\footnotesize
\begin{tabular}{@{}lcccccccc@{}}
\toprule
Model & Segment & Pasted & Recolor & Recolor-both & Paste-both & Seam & Removed & Repainted \\
\midrule
\salrow{QwenTwentySevenB}
\salrow{QwenNineB}
\salrow{QwenFourB}
\salrow{InternVLThirtyEightB}
\salrow{LlavaOneVisionTwoEightB}
\salrow{GemmaThirtyOneB}
\salrow{GemmaTwelveB}
\salrow{MistralTwentyFourB}
\salrow{GlmNineB}
\salrow{MolmoTwoOSevenB}
\bottomrule
\end{tabular}
\caption{Edit salience per model and kind (--: not measured).}
\label{S-tab:salience}
\end{table*}

\section{Exploratory boundary conditions}
\label{S-sec:exploratory}

The analyses in this section were exploratory and were not registered.
\Cref{S-fig:threshold} shows the exploratory size sweep that the paper cites: an added segment of 20 to 160 pixels in a drawing, and a pasted object whose longer side is 48 to 192 pixels.

\thresholdfigure

\Cref{S-tab:sweep} gives the counts behind the sweep.

\begin{table}[t]
\centering
\scriptsize
\setlength{\tabcolsep}{3pt}
\begin{tabular}{@{}llcccc@{}}
\toprule
Model & Element & $n$ & El.\ in 2 & El.\ in 1 & Identical \\
\midrule
\rowsnm{SweepRows}
\bottomrule
\end{tabular}
\caption{Exploratory size sweep: pairs answered ``Different''.}
\label{S-tab:sweep}
\end{table}

In \cref{S-tab:sweep}, ``El.\ in 2'' and ``El.\ in 1'' give the complete pairs answered ``Different'' with the element in Image~2 and in Image~1, and ``Identical'' the identical pairs answered ``Different''.

{\small
\renewcommand*{\backrefalt}[4]{}\renewcommand*{\backref}[1]{}
}
\end{document}